\documentclass{bytedance}

\usepackage{amsmath,amssymb}
\let\cite\citep
\definecolor{citationblue}{HTML}{000000}
\definecolor{reviewblue}{HTML}{000000}
\newcommand{\rev}[1]{#1}
\newcommand{\citechange}[1]{\textcolor{citationblue}{#1}}
\definecolor{gaincolor}{HTML}{186342}
\newcommand{\gain}[1]{\kern0.1em\raisebox{-0.22ex}{\scriptsize\color{gaincolor}#1}}

\newsavebox{\paperTable}
\newenvironment{fittable}{\begin{lrbox}{\paperTable}}{%
  \end{lrbox}%
  \ifdim\wd\paperTable>\linewidth
    \resizebox{\linewidth}{!}{\usebox{\paperTable}}%
  \else
    \usebox{\paperTable}%
  \fi}

\title{DocRLVR: Self-Supervised Reinforcement Learning with Verifiable Rewards for Long Document Understanding}
\renewcommand{\authorlist}{%
  \authorformat[1]{Wenyu Ruan}, \authorformat[1]{Hao Yan}, \authorformat[1]{Yuyi Zhang}, \authorformat[1]{Xiaojin Zhang}, \authorformat[2]{Minghui Liao}\\
  \authorformat[1]{Yuliang Liu}, \authorformat[1\dagger]{\textcolor{reviewblue}{Wei Chen}}, \authorformat[1\dagger]{\textcolor{reviewblue}{Xiang Bai}}}
\affiliation[1]{Huazhong University of Science and Technology}
\affiliation[2]{Huawei}
\abstract{OCR-free multi-page document question answering requires a model to both route evidence across pages and ground answers to fine-grained visual regions. Existing post-training methods for this setting often rely on question-answer supervision or teacher-distilled reasoning traces, which are costly to obtain and may transfer poorly beyond the training task. We propose \textbf{\emph{DocRLVR}}, a self-supervised reinforcement learning framework that derives verifiable rewards directly from unlabeled document images. Instead of using VQA labels, DocRLVR constructs structure-induced training episodes from intrinsic document regularities and optimizes the model with deterministic verifiers. Experiments on five vision-language backbones and five multi-page document VQA benchmarks show that DocRLVR consistently improves downstream performance using only 2k unlabeled training documents. Further analysis shows that DocRLVR improves both cross-page reasoning and fine-grained grounding, and transfers better out of domain than several QA-centered post-training baselines.}
\checkdata[Code]{\url{https://github.com/yzqcn5b4sb-cloud/DocRLVR}}
\checkdata[Corresponding authors]{\textcolor{reviewblue}{\textsuperscript{\ensuremath{\dagger}}Wei Chen (\href{mailto:lemuria_chen@hust.edu.cn}{\texttt{lemuria\_chen@hust.edu.cn}}), Xiang Bai (\href{mailto:xbai@hust.edu.cn}{\texttt{xbai@hust.edu.cn}})}}

\renewcommand{\bibnumfmt}[1]{\textcolor{citationblue}{[#1]}}
\begin{document}
\maketitle

\section{Introduction}

Multimodal large language models (MLLMs) have shown strong performance on single-page document understanding, but they remain limited on \emph{multi-page document} question answering. In this setting, a model must route evidence across pages, integrate dispersed information \citechange{\cite{obgyn2026}}, and ground answers to fine-grained visual regions \citechange{\cite{visuriddles2025,unicar2026}}. These challenges are particularly pronounced in the OCR-free setting, where the model directly reasons over raw page images without relying on external transcripts or parsing systems. Existing approaches improve long-document VQA in two main ways. Some methods externalize document understanding through OCR, retrieval, or agentic pipelines that reduce the context before answer generation \cite{cho2025m3docvqa, suri2025visdom, jain2025simpledoc}. \citechange{Related agents perform schema linking \cite{autolink2026} and evidence-conditioned collaboration \cite{evidence2026}.} Others develop end-to-end vision-language models that directly process multiple pages as visual input \cite{blau2024gram, hu2025mplug, 2026PDF}. However, post-training such systems still largely relies on \emph{VQA-centered supervision}, including annotated VQA pairs, evidence labels, or reasoning traces distilled from stronger teacher models.

This dependence on VQA-centered supervision has two drawbacks. First, collecting multi-page VQA annotations or teacher-distilled trajectories is expensive and difficult to scale. Second, such supervision is tightly tied to downstream VQA objectives, which may limit transfer beyond the training setup. This motivates our core question: \emph{can OCR-free multi-page document understanding be improved without using any VQA labels or teacher-generated traces?}

In this paper, we show that unlabeled documents themselves provide useful self-supervision. Multi-page documents contain intrinsic structural signals that are directly available from raw page images: pages have a natural order, and any visual crop has a precise source page and location. Based on this observation, we propose DocRLVR, a self-supervised post-training framework that constructs transformation-induced training episodes from unlabeled documents and optimizes the model with deterministic verifiers. We instantiate two proxy task families: \emph{Global Page Reordering} (GPR), which asks the model to recover the original order from shuffled page images, and \emph{Visual Patch Localization} (VPL), which asks the model to locate an augmented visual crop in the document or reject it when the evidence is absent. Both tasks are derived solely from raw page images and require no VQA supervision.

Experiments on five instruction-tuned vision-language backbones and five multi-page document VQA benchmarks show that DocRLVR consistently improves downstream performance using only 2k unlabeled training documents. Further analysis shows that the two proxy tasks induce different capabilities: GPR mainly strengthens cross-page reasoning, while VPL more strongly improves fine-grained grounding and refusal. Under matched training documents, DocRLVR also shows better out-of-domain transfer than several VQA-centered post-training baselines.

The main contributions of this paper are threefold: 1) We introduce a document-centered self-supervised post-training view for OCR-free multi-page document VQA, using intrinsic document structure as automatically verifiable supervision; 2) We propose DocRLVR, a self-supervised reinforcement learning framework instantiated with two raw-image-only proxy task families, GPR and VPL; and 3) We show that DocRLVR consistently improves downstream document VQA across diverse backbones without using VQA labels or teacher-distilled reasoning traces. 

\section{Related Work}

\paragraph{Long Document Question-Answering}
Recent methods predominantly rely on QA supervision to optimize multi-hop reasoning and evidence retrieval in long documents. They deploy supervised fine-tuning or reinforcement learning to align models with human annotations or distilled reasoning trajectories. For instance, current models utilize evidence page-guided optimization \cite{xiong2026docr1}, distilled structured trajectories \cite{yan2026docseeker}, agent-based sequential retrieval \cite{zheng2026doc, lin2026mmdocr1}, or explicit rule-based intermediate steps \cite{yu2025docthinker}. Beyond answer generation, comprehensive understanding demands fine-grained visual grounding \cite{ma2026citevqa, feng2026docscope} and the capacity to abstain from unanswerable queries \cite{ma2024mmlongbench, whitehead2022reliable, guo2024unk}. \citechange{However, these post-training methods rely on expensive downstream QA labels, annotated evidence pages, or proprietary teacher models to formulate training signals.} Our work explores an alternative, investigating whether these foundational routing, grounding, and refusal capabilities can emerge naturally without relying on external QA datasets entirely.

\begin{figure}[!htbp]
    \centering
\captionsetup{font={small,color=reviewblue},labelfont={color=reviewblue}}
    \includegraphics[width=0.88\textwidth]{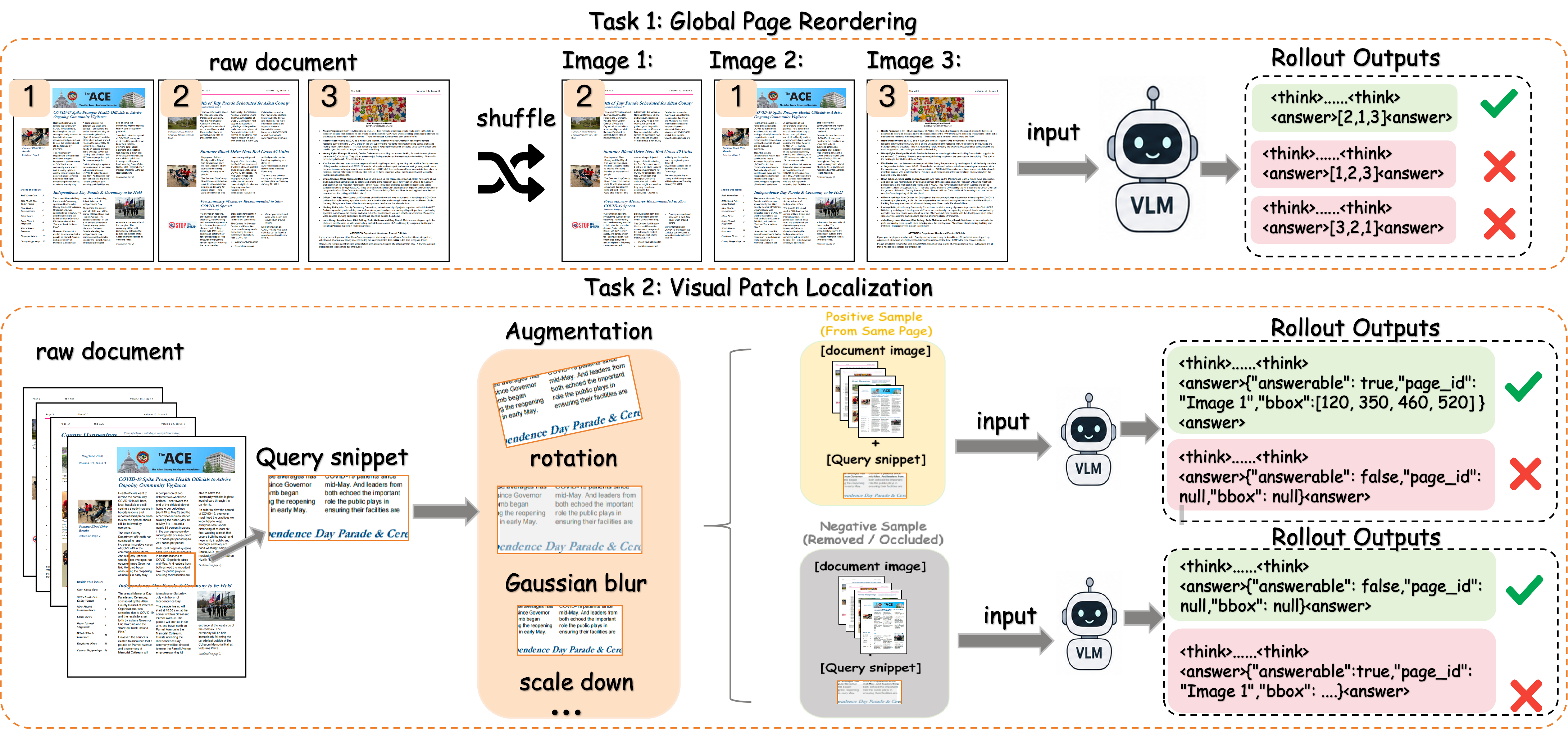}
    \caption{Overview of the proposed self-supervised DocRLVR framework. The optimization is driven by two independent structure-induced proxy tasks: 1) the \emph{Global Page Reordering} task forces the model to reconstruct shuffled image sequences; and 2) the \emph{Visual Patch Localization} task requires the model to anchor local visual snippets or reject absent evidence.}
    \label{fig:framework}
\end{figure}

\paragraph{Document Representation Learning} 

\citechange{Self-supervised learning~\cite{liu2021self} conventionally supports document understanding by extracting training signals from unannotated corpora to initialize visual, textual, and layout representations \cite{li2021selfdoc, gu2021unidoc, li2022dit, appalaraju2023docformerv2, wang2021layoutreader}. While concurrent studies have begun exploring self-supervised reinforcement learning for multimodal models, these methods rely primarily on single-image heuristics confined to conventional visual features \cite{guo2025ssl4rl, xie2026ssl}. In contrast, our approach directly targets complex multi-page scenarios by formulating verifiable proxy tasks from the inherent global structural relationships of long documents, explicitly cultivating native multi-page comprehension capabilities.}

\section{Method}
\label{sec:method}

\subsection{Overview}
\label{sec:method_overview}

We study OCR-free \emph{Multi-Page Document} VQA, where a document is represented only by its raw page images,
\begin{equation}
D=[\mathbf{I}_1,\mathbf{I}_2,\ldots,\mathbf{I}_N].
\end{equation}
At downstream inference time, the vision-language model (VLM) answers a text question by directly attending to all page images, without relying on external OCR transcripts, retrieval tools, or parsing agents.

Our goal is not to synthesize pseudo-VQA data, but to derive \emph{self-supervised RL training episodes} from simple transformations of unlabeled documents. We seek transformations that satisfy two properties: 1) they can be constructed directly from raw page images alone; and 2) they induce targets whose correctness is objective and cheaply verifiable, without relying on heuristic matching of free-form answers or LLM-based judges. This setup allows us to directly test whether transformation-induced verifiable rewards can improve downstream long-document VQA.

We call the resulting framework \textbf{DocRLVR} (\emph{\textbf{Doc}ument \textbf{R}einforcement \textbf{L}earning with \textbf{V}erifiable \textbf{R}ewards}). Given an unlabeled document \(D\) and a transformation \(\mathcal{T}\), an episode generator constructs an input instance \(\mathbf{X}\) and a deterministic target \(\mathbf{Y}^*\):
\begin{equation}
(\mathbf{X},\mathbf{Y}^*)=\mathcal{G}(D,\mathcal{T}).
\end{equation}
The VLM samples a structured response
\begin{equation}
\mathbf{Y}\sim \pi_\theta(\cdot\mid \mathbf{X}),
\end{equation}
and a deterministic verifier assigns reward by comparing the \emph{parsed final answer} against the transformation-derived target:
\begin{equation}
R=\mathcal{V}(\mathbf{Y},\mathbf{Y}^*).
\end{equation}
During RLVR training, multiple responses are sampled for each input and optimized with policy-gradient updates to maximize expected verifiable reward. 

For all DocRLVR tasks considered in this paper, the model outputs a response with a free-form reasoning block and a final short answer block: \texttt{<think> ... </think> <answer> ... </answer>}. We do not supervise the reasoning text in \texttt{<think>}; the verifier parses only the final answer in \texttt{<answer>}. This permits unconstrained intermediate reasoning while keeping reward computation deterministic. We instantiate DocRLVR with two raw-image-only task families: \emph{Global Page Reordering} to foster multi-hop reasoning across pages, and \emph{Visual Patch Localization} to enforce fine-grained visual grounding and spatial alignment. 

\subsection{Task 1: Global Page Reordering (GPR)}
\label{sec:task_reordering}

Given a document \(D=[\mathbf{I}_1,\ldots,\mathbf{I}_N]\), we sample a random permutation \(\sigma\) and form a shuffled image sequence
\begin{equation}
D^\sigma = [\mathbf{I}_{\sigma_1},\ldots,\mathbf{I}_{\sigma_N}].
\end{equation}
The shuffled page images are presented to the VLM as an interleaved text-image sequence, where each displayed page image is preceded by a visible input identifier:
$$
\mathbf{X}_{\mathrm{ord}}^\sigma =
[
\texttt{Image 1:}, \mathbf{I}_{\sigma_1},
\ldots,
\texttt{Image N:}, \mathbf{I}_{\sigma_N}
].
$$
Here, \texttt{Image 1}, \ldots, \texttt{Image N} are visible input identifiers assigned according to the displayed order after shuffling. The model is prompted to recover the original document order by outputting a permutation list of these image identifiers, as illustrated in Figure~\ref{fig:framework}. Formally, the target order is
\begin{equation}
\mathbf{Y}_{\mathrm{ord}}^*
=
[j_1,\ldots,j_N],
\qquad
\sigma_{j_k}=k,
\end{equation}
where \(j_k\) denotes the displayed image index corresponding to the \(k\)-th image in the original document order. Equivalently, the target sequence \(\mathbf{Y}_{\mathrm{ord}}^*\) corresponds to the inverse permutation \(\sigma^{-1}\) applied to the displayed indices.

This task is self-supervised because the target is induced directly by the sampled permutation. The verifier first checks whether the final answer can be parsed as the required list of integers. Invalid outputs receive zero reward. For valid predictions, we combine a binary format reward $R_{\mathrm{fmt}}$, exact-match reward, global pairwise order consistency, and adjacency recovery:
\begin{equation}
R_{\mathrm{ord}}
=
\lambda_{\mathrm{fmt}}R_{\mathrm{fmt}}
+
\lambda_{\mathrm{em}}R_{\mathrm{em}}
+
\lambda_{\tau}R_{\tau}
+
\lambda_{\mathrm{adj}}R_{\mathrm{adj}}.
\end{equation}
 Here, \(R_{\mathrm{em}}\) is a binary reward for the exact recovery of the full page order. To provide partial credit, \(R_{\tau}\) measures global pairwise ordering consistency using Kendall's \(\tau\)~\cite{abdi2007kendall} coefficient linearly mapped to the \([0,1]\) range, and \(R_{\mathrm{adj}}\) computes \emph{the fraction of correctly recovered adjacent page transitions} out of all valid transitions. 

\subsection{Task 2: Visual Patch Localization (VPL)}
\label{sec:task_localization}

Given a document \(D=[\mathbf{I}_1,\ldots,\mathbf{I}_N]\), we sample a random source page index \(s\) and a random rectangular region from \(\mathbf{I}_s\) to construct a \emph{visual query crop}. The crop provenance directly provides the supervision signal: the model is required to recover where this visual query originates in the document. 

To avoid trivial blank queries, we retain only crops whose estimated background-pixel ratio is below a fixed threshold (90\% in this paper), with the background color estimated from simple image-level pixel statistics. The sampled region need not correspond to a semantic unit such as a \emph{paragraph}, \emph{table}, or \emph{figure}; it is simply a random non-blank patch. Before being used as the query, the image crop is randomly augmented with spatial and photometric perturbations, such as \emph{random scaling}, \emph{rotation}, and \emph{noise injection}. These augmentations affect only the query crop: the target box remains the original source-region box on the unmodified document image.

For answerable instances, the source image and source region remain in the input document. The input sequence is
$$
\mathbf{X}_{\mathrm{loc}} =
[
\texttt{Image 1:}, \mathbf{I}_{1},
\ldots,
\texttt{Image N:}, \mathbf{I}_{N}, 
\texttt{Query:}, \mathbf{Q}
].
$$
Here, \(\mathbf{Q}\) denotes the augmented visual query crop. \texttt{Image 1}, \ldots, \texttt{Image N} are input-side image identifiers assigned according to the displayed order. The gold target is
\begin{equation}
\mathbf{Y}_{\mathrm{loc}}^*
=
(z^*,i^*,\mathbf{b}^*),
\end{equation}
where \(z^*=\texttt{true}\), \(i^*\) is the visible source image identifier, and \(\mathbf{b}^*=(x_1^*,y_1^*,x_2^*,y_2^*)\) is the source bounding box normalized and quantized to the integer range $[0,1000]$. The final answer is parsed as a compact JSON object containing answerability, the image identifier, and the bounding box, as illustrated in Figure~\ref{fig:framework}.

\begin{table}[!htbp]\color{reviewblue}
\captionsetup{font={small,color=reviewblue},labelfont={color=reviewblue}}
    \centering
    \small
    \begin{lrbox}{\paperTable}
    \begin{tabular}{ll cccccc}
        \toprule
        Model & Configuration & DUDE & MPDoc & Slide & LongDoc & MMLong \\
        & & (ANLS) & (ANLS) & (F1) & (Acc) & (Acc) \\
        \midrule
        \multirow{3}{*}{Qwen2.5-VL (3B)}
        & Baseline               & 47.05 & 83.33 & 63.68 & 32.91 & 21.92 \\
        & \quad + Task 1 (GPR)   & 49.88\gain{+2.83} & \textbf{84.39}\gain{+1.06} & 67.69\gain{+4.01} & \textbf{37.70}\gain{+4.79} & 24.99\gain{+3.07} \\
        & \quad + Task 2 (VPL) & \textbf{50.03}\gain{+2.98} & 84.28\gain{+0.95} & \textbf{67.72}\gain{+4.04} & 36.47\gain{+3.56} & \textbf{25.37}\gain{+3.45} \\
        \midrule
        \multirow{3}{*}{Qwen2.5-VL (7B)}
        & Baseline               & 51.05 & 85.94 & 68.88 & 49.97 & 29.68 \\
        & \quad + Task 1 (GPR)   & \textbf{53.70}\gain{+2.65} & 87.15\gain{+1.21} & 73.70\gain{+4.82} & \textbf{52.43}\gain{+2.46} & \textbf{34.46}\gain{+4.78} \\
        & \quad + Task 2 (VPL) & 53.44\gain{+2.39} & \textbf{87.23}\gain{+1.29} & \textbf{74.10}\gain{+5.22} & 51.81\gain{+1.84} & 34.26\gain{+4.58} \\
        \midrule
        \multirow{3}{*}{Qwen3-VL (4B)}
        & Baseline               & 52.41 & 84.13 & 69.07 & 51.76 & 43.12 \\
        & \quad + Task 1 (GPR)   & \textbf{54.92}\gain{+2.51} & 85.40\gain{+1.27} & \textbf{74.74}\gain{+5.67} & 53.98\gain{+2.22} & 47.53\gain{+4.41} \\
        & \quad + Task 2 (VPL) & 54.47\gain{+2.06} & \textbf{85.51}\gain{+1.38} & 74.17\gain{+5.10} & \textbf{54.32}\gain{+2.56} & \textbf{48.29}\gain{+5.17} \\
        \midrule
        \multirow{3}{*}{Qwen3-VL (8B)}
        & Baseline               & 54.08 & 86.50 & 73.58 & 59.29 & 49.51 \\
        & \quad + Task 1 (GPR)   & 57.27\gain{+3.19} & \textbf{87.56}\gain{+1.06} & 76.49\gain{+2.91} & 60.93\gain{+1.64} & 51.19\gain{+1.68} \\
        & \quad + Task 2 (VPL) & \textbf{57.75}\gain{+3.67} & 87.34\gain{+0.84} & \textbf{80.14}\gain{+6.56} & \textbf{61.46}\gain{+2.17} & \textbf{54.96}\gain{+5.45} \\
        \midrule
        \multirow{3}{*}{InternVL3.5 (4B)}
        & Baseline               & 47.73 & 76.55 & 55.91 & 40.42 & 17.81 \\
        & \quad + Task 1 (GPR)   & 48.85\gain{+1.12} & \textbf{80.01}\gain{+3.46} & \textbf{58.38}\gain{+2.47} & \textbf{43.92}\gain{+3.50} & 19.56\gain{+1.75} \\
        & \quad + Task 2 (VPL) & \textbf{49.12}\gain{+1.39} & 79.84\gain{+3.29} & 57.83\gain{+1.92} & 42.62\gain{+2.20} & \textbf{20.31}\gain{+2.50} \\
        \bottomrule
    \end{tabular}
    \end{lrbox}
\resizebox{\linewidth}{!}{\usebox{\paperTable}}
    \caption{Main results of DocRLVR on five multi-page document VQA benchmarks across diverse VLM backbones. DocRLVR post-training uses only 2k unlabeled external PDFs, without any VQA supervision or model distillation.}
    \label{tab:main_result}
\end{table}

We also construct unanswerable instances to prevent an always-localize policy. We use two simple transformations: 1) removing the source image from the input document and re-indexing the remaining images; and 2) constructing a cross-document mismatch by pairing the query crop with another document, or by replacing the visible document while keeping the current query crop. For these instances, \(z^*=\texttt{false}\), and both the image identifier and bounding box are \texttt{null}.

The verifier first checks whether the final answer follows the required JSON schema; malformed outputs receive zero reward. Well-formed outputs receive a format reward \(R_{\mathrm{fmt}}\). For answerable instances, we use
\begin{equation}
R_{\mathrm{loc}}^+
=
\lambda_{\mathrm{fmt}}R_{\mathrm{fmt}}
+
\lambda_{\mathrm{ans}}R_{\mathrm{ans}}
+
\lambda_{\mathrm{img}}R_{\mathrm{img}}
+
\lambda_{\mathrm{box}}R_{\mathrm{box}},
\end{equation}
where \(R_{\mathrm{ans}}\) and \(R_{\mathrm{img}}\) are binary rewards for correct answerability prediction and gold image identifier matching, respectively. \(R_{\mathrm{box}}\) is based on the \emph{Generalized Intersection-over-Union} (GIoU)~\cite{rezatofighi2019generalized} between the predicted and gold boxes, which is mapped to \([0,1]\). In implementation, \(R_{\mathrm{box}}\) is applied only when the predicted image identifier matches the gold source image; otherwise, it is zero. For unanswerable instances, the reward encourages correct refusal:
\begin{equation}
R_{\mathrm{loc}}^-
=
\lambda_{\mathrm{fmt}}R_{\mathrm{fmt}}
+
\lambda_{\mathrm{ref}}R_{\mathrm{ref}}.
\end{equation}
Here, \(R_{\mathrm{ref}}\) is a strict binary reward that requires the model to jointly predict the query as unanswerable with null image and box fields. Full reward definitions, prompt templates and implementation details for both tasks are provided in Appendix A.

\section{Experiment}

\subsection{Experimental Setup}
\label{sec:exp_setup}

\noindent\textbf{{Benchmarks and Metrics}} \quad We evaluate our method on five representative multi-page document VQA benchmarks: MPDocVQA~\cite{Rub2023Hierarchical}, DUDE~\cite{van2023document}, SlideVQA~\cite{tanaka2023slidevqa}, LongDocURL~\cite{deng2025longdocurl} and MMLongBench-Doc~\cite{ma2024mmlongbench}. We follow the official evaluation protocols of all benchmarks. For \emph{MMLongBench-Doc} and \emph{LongDocURL}, we adopt the official two-stage protocol: LLM-based short-answer extraction from free-form responses, followed by rule-based scoring (generalized \textbf{ACC} or \textbf{F1}). For \emph{DUDE} and \emph{MPDocVQA}, we report \textbf{ANLS}; for \emph{SlideVQA}, we report token-level \textbf{F1}. For further analysis, we additionally report fine-grained evidence localization performance on \emph{DUDE}.

\noindent\textbf{{Backbones and Training Data}} \quad We instantiate DocRLVR on five instruction-tuned VLM backbones: \emph{InternVL3.5-4B}~\cite{wang2025internvl3_5}, \emph{Qwen2.5-VL-3B / 7B}~\cite{xu2025qwen25vl}, and \emph{Qwen3-VL-4B / 8B}~\cite{qwen2025qwen3vl}. All experiments keep the model architecture unchanged and apply DocRLVR purely as a post-training method. Unless otherwise specified, self-supervised training uses an external corpus of \emph{2k unlabeled PDFs}, constructed from four sources: \emph{pdfa-eng-wds} (80\%), \emph{arXiv} (10\%), \emph{NBER} (5\%), and \emph{World Bank Reports} (5\%). We first perform document-level deduplication against all five downstream benchmarks and retain only documents within \emph{2 to 15 pages} to fit full-document visual inputs within limited GPU memory; the final external training corpus contains \emph{2k documents}. For fairness-controlled comparisons against VQA-Centered post-training, we additionally construct a second self-supervised corpus of \emph{2k documents} by filtered sampling from the \emph{DUDE} training split.

\noindent\textbf{{Training Details}} \quad For most experiments, the two tasks are trained independently, and we report their performance separately. In the RLVR training, we utilize the standard \emph{GRPO}~\citechange{\cite{shao2024deepseekmath,guo2025deepseek}} algorithm implemented in \emph{verl}~\cite{sheng2024hybridflow}, using group size $G{=}8$, sampling temperature $1.0$, global batch size $32$, peak learning rate $1\times10^{-6}$, KL coefficient $\beta{=}0.005$, and one training epoch. All our training and evaluation runs are conducted on 8 $\times$ A100 GPUs (80GB each). For reward weighting, both tasks use $\lambda_{\mathrm{fmt}}{=}0.1$. For \emph{Task 1}, we set $\lambda_{\tau}{=}0.4$, $\lambda_{\mathrm{adj}}{=}0.4$, and $\lambda_{\mathrm{em}}{=}0.1$. For \emph{Task 2}, we set $\lambda_{\mathrm{ans}}{=}0.3$, $\lambda_{\mathrm{img}}{=}0.3$, $\lambda_{\mathrm{box}}{=}0.3$, and $\lambda_{\mathrm{ref}}{=}0.9$.

\begin{table}[!htbp]
    \centering
\captionsetup{font={small,color=reviewblue},labelfont={color=reviewblue}}
    \small
    \begin{fittable}
    \begin{tabular}{l ccc c ccc c}
        \toprule
        \multirow{4}{*}{Training Paradigm} & \multicolumn{4}{c}{Qwen3-VL-8B} & \multicolumn{4}{c}{Qwen3-VL-4B} \\
        \cmidrule(lr){2-5} \cmidrule(lr){6-9}
        & DUDE & \multicolumn{2}{c}{MMLongBench} & LongDoc & DUDE & \multicolumn{2}{c}{MMLongBench} & LongDoc \\
        & \textit{In-Domain} & \multicolumn{3}{c}{\textit{Out-of-Domain}} & \textit{In-Domain} & \multicolumn{3}{c}{\textit{Out-of-Domain}} \\
        \cmidrule(lr){2-2} \cmidrule(lr){3-5} \cmidrule(lr){6-6} \cmidrule(lr){7-9}
        & ANLS & Acc & F1 & Acc & ANLS & Acc & F1 & Acc \\
        \midrule
        Base Model & 54.08 & 49.51 & 48.17 & 59.29 & 52.41 & 43.12 & 40.20 & 51.76 \\
        \midrule
        \multicolumn{9}{l}{\textit{\textbf{VQA-Centered} Supervision Baselines}} \\ \midrule
        \quad SFT on VQA short answers & 54.90 & 48.50 & 47.70 & 56.89 & 53.66 & 40.69 & 39.02 & 47.50 \\
        \quad GRPO on VQA rewards & 53.85 & 50.47 & 49.65 & 59.78 & 52.90 & 44.61 & 43.26 & 52.65 \\
        \rev{\quad DocR1~\cite{xiong2026docr1}} & \rev{---} & \rev{---} & \rev{---} & \rev{---} & \rev{55.18} & \rev{41.47} & \rev{41.53} & \rev{---} \\
        \quad DocSeeker: SFT on distilled traces & \underline{62.39} & 51.34 & 49.14 & 49.42 & \underline{60.39} & 46.51 & 43.94 & 49.28 \\
        \quad DocSeeker: distilled SFT + GRPO & \textbf{62.42} & 52.40 & 49.37 & 49.10 & \textbf{63.84} & 45.71 & 42.94 & 49.70 \\
        \midrule
        \multicolumn{9}{l}{\textit{\textbf{Document-Centered} Self-Supervised (Ours)}} \\ \midrule
        \quad \textbf{DocRLVR (Task 1: GPR)} & 57.43 & \underline{52.61} & \underline{50.49} & \underline{61.41} & 55.14 & \underline{47.67} & \underline{47.46} & \underline{54.13} \\
        \quad\quad $\hookrightarrow$ no RL: SFT on GPR proxy targets & 53.23 & 48.19 & 47.04 & 57.93 & 52.12 & 40.71 & 40.32 & 49.41 \\
        \quad \textbf{DocRLVR (Task 2: VPL)} & 57.18 & \textbf{54.14} & \textbf{51.66} & \textbf{61.76} & 54.52 & \textbf{48.41} & \textbf{47.92} & \textbf{54.76} \\
        \quad\quad $\hookrightarrow$ no RL: SFT on VPL proxy targets & 52.75 & 48.77 & 47.19 & 56.46 & 52.53 & 40.85 & 38.13 & 46.86 \\
        \bottomrule
    \end{tabular}
    \end{fittable}
    \caption{Controlled comparison of post-training paradigms under matched training documents. All models train on the same 2k documents from the DUDE training split (in-domain); VQA-centered baselines additionally use DUDE VQA labels, and DocSeeker uses \textcolor{black}{Gemini-3-distilled reasoning traces}. \emph{MMLongBench-Doc} and \emph{LongDocURL} evaluate out-of-domain transfer.}
    \label{tab:paradigm_analysis}
\end{table}

\subsection{Main Results}
\label{sec:main_results}

We post-train five instruction-tuned VLM backbones on the external corpus of 2k unlabeled PDFs described in the previous subsection, using GRPO directly without SFT cold-start. \emph{Task 1} (GPR) and \emph{Task 2} (VPL) are trained separately and evaluated on five downstream document VQA benchmarks. As shown in Table~\ref{tab:main_result}, both task families improve performance consistently across all five backbones, supporting the core motivation of DocRLVR: \emph{self-supervised RLVR post-training based solely on intrinsic document-structure signals can transfer to downstream document VQA}, without VQA supervision, teacher distillation, or external tools.

These gains are unlikely to be explained by answer-format learning. During self-supervised RLVR training, the model solves non-VQA proxy tasks whose final answers are structured objects such as permutation lists or JSON fields, whereas downstream document VQA requires free-form textual answers. The observed transfer therefore suggests that DocRLVR improves more general document understanding capabilities rather than task-specific output formatting. Besides, neither task uniformly dominates the other: both deliver consistent gains, with their relative advantages varying across benchmarks and backbones.

The gains are particularly evident on benchmarks that place heavier demands on long-context reasoning and cross-page evidence aggregation. For example, on \emph{MMLongBench-Doc}, \emph{Task 2} improves \emph{Qwen3-VL (8B)} from 49.51 to 54.96 (\(+5.45\)). \rev{The improvements on \emph{MMLongBench-Doc} also hold across three training seeds for Qwen3-VL-4B, with accuracies of $47.66\pm0.20$ for GPR and $48.41\pm0.47$ for VPL.} We also observe clear transfer on \emph{SlideVQA}: although the self-supervised corpus contains no presentation slides, performance improves on all five backbones, with average gains of about \(+4.0\) for \emph{Task 1} and \(+4.6\) for \emph{Task 2}, reaching \(+6.56\) at best.

\subsection{Comparison with VQA-Centered Post-Training}
\label{sec:compare_qa_centered}

We next compare DocRLVR against alternative post-training paradigms under a strictly matched training-document setting. The goal is to isolate the effect of the \emph{training signal} rather than the source documents themselves. Following common GRPO practice~\cite{meng2025mm}, we first select informative DUDE training instances of intermediate difficulty using \emph{Qwen3-VL-4B}~\cite{qwen2025qwen3vl}, and use the resulting 2k documents for all methods in Table~\ref{tab:paradigm_analysis}. Since these training documents come from DUDE, we treat \emph{DUDE} as in-domain and \emph{MMLongBench-Doc} / \emph{LongDocURL} as out-of-domain evaluation. Table~\ref{tab:paradigm_analysis} compares three types of post-training signals under this matched-document setting: direct VQA supervision, VQA-centered GRPO, and our document-centered self-supervision. The VQA-centered baselines include \emph{SFT on VQA short answers}, \emph{GRPO on VQA rewards}, and \emph{DocSeeker}~\cite{yan2026docseeker}, a strong SOTA baseline that leverages \textcolor{black}{Gemini-3-distilled reasoning traces} before mixed-reward GRPO training with answer reward and localization reward. In contrast, DocRLVR uses the same 2k DUDE documents but discards VQA labels entirely, deriving supervision only from self-supervised GPR/VPL proxy tasks.

The main finding is that, under identical training documents, VQA-centered supervision is consistently less transferable than self-supervised DocRLVR. For both Qwen3-VL-8B and Qwen3-VL-4B, \emph{DocRLVR (Task 2)} achieves the best out-of-domain results on both \emph{MMLongBench-Doc} and \emph{LongDocURL}. On \emph{Qwen3-VL-8B}, it reaches 54.14 / 61.76, compared with 50.47 / 59.78 for \emph{GRPO on VQA rewards}; on \emph{Qwen3-VL-4B}, it improves from 44.61 to 48.41 on \emph{MMLongBench-Doc} and from 52.65 to 54.76 on \emph{LongDocURL}. \emph{DocRLVR (Task 1)} is also consistently competitive, outperforming direct VQA-SFT and VQA-GRPO on the out-of-domain benchmarks for both model sizes.

Another observation is that the gain comes from RLVR rather than proxy labels alone. Replacing DocRLVR with direct \emph{SFT on GPR/VPL proxy targets} yields uniformly worse results, often below the base model. This suggests that the proxy tasks are useful not because they provide another supervised target format, but because they enable verifiable-reward RL optimization. \emph{DocSeeker} provides an informative contrast, the strongest baseline on in-domain \emph{DUDE} (62.42 on 8B and \textcolor{black}{63.84} on 4B), indicating that distilled VQA-centered supervision is effective when training and evaluation are closely matched. However, its out-of-domain transfer is clearly weaker than that of DocRLVR. Notably, both DocSeeker variants fall below the base model on \emph{LongDocURL}, indicating negative transfer, while the added RL stage brings only marginal benefit over distilled SFT. We also observe that replacing the external unlabeled corpus in Table~\ref{tab:main_result} with DUDE-sourced documents yields highly comparable DocRLVR performance, suggesting that the benefit of DocRLVR is not tightly coupled to a specific unlabeled document source. We defer comparisons with a broader set of document-VQA baselines, such as OCR-based, RAG-based and multi-agent-based systems, to Appendix~B. 

\begin{table}[!htbp]
    \centering
\captionsetup{font={small,color=reviewblue},labelfont={color=reviewblue}}
    \small
    \setlength{\tabcolsep}{4.5pt}
    \begin{fittable}
    \begin{tabular}{l cccc c cccc}
        \toprule
        \multirow{2}{*}{Variant} & \multicolumn{4}{c}{MMLongBench-Doc} & & \multicolumn{4}{c}{DUDE (Evidence Subset)} \\
        \cmidrule(lr){2-5} \cmidrule(lr){7-10}
        & Single & Cross & Unans. & Overall & & P. Recall & IoU@0.5 & IoU@0.1 & ANLS \\
        \midrule
        Base model (Qwen3-VL 4B) & 52.21 & 28.77 & 47.13 & 43.12 & & 85.75 & 8.79 & 26.50 & 53.64 \\
        \midrule
        \multicolumn{10}{l}{\textit{Task 1 (GPR): Multi-hop Reasoning Analysis}} \\
        \quad DocRLVR (Task 1: GPR) & \underline{57.35} & \textbf{44.26} & 32.79 & \textbf{47.53} & & \textbf{86.18} & \textbf{9.12} & \textbf{28.62} & \textbf{54.84} \\
        \quad\quad $\hookrightarrow$ w/o adjacency reward & \textbf{58.32} & \underline{38.06} & \textbf{34.84} & \underline{46.37} & & \underline{86.00} & \underline{8.96} & \underline{26.96} & 54.59 \\
        \quad\quad $\hookrightarrow$ w/o Kendall-$\tau$ reward & 58.05 & 37.71 & 31.56 & 45.53 & & 84.58 & 8.33 & 26.31 & \underline{54.69} \\
        \quad\quad $\hookrightarrow$ exact-match reward only & 55.78 & 35.86 & \underline{33.20} & 44.14 & & 84.61 & 7.94 & 26.28 & 54.38 \\
        \midrule
        \multicolumn{10}{l}{\textit{Task 2 (VPL): Fine-grained Grounding and Refusal Analysis}} \\
        \quad DocRLVR (Task 2: VPL) & \underline{57.77} &  37.15 & \textbf{47.54} & \textbf{48.29} & & \textbf{89.67} & \textbf{13.88} & \textbf{40.20} & \textbf{57.81} \\
        \quad\quad $\hookrightarrow$ w/o negative samples & 55.52 & \textbf{38.28} & 41.39 & 46.78 & & \underline{88.92} & \underline{13.55} & \underline{35.95} & 55.50 \\
        \quad\quad $\hookrightarrow$ w/o query visual augmentation & \textbf{58.65} & \underline{38.25} & 42.62 & 47.62 &  & 88.35 & 11.99 & 31.66 & 56.77 \\
        \quad\quad $\hookrightarrow$ w/o box reward & 55.94 & 37.16 & 43.03 & 46.18& & 87.50 & 10.98 & 29.23 & 56.44 \\
        \quad\quad $\hookrightarrow$ replace GIoU with IoU reward & 57.35 & 37.97 & \underline{45.90} &\underline{48.18} & & 88.85 & 12.67 & 33.55 & \underline{57.20} \\
        \bottomrule
    \end{tabular}
    \end{fittable}
    \caption{Task-wise capability analysis of proxy tasks \emph{GPR} and \emph{VPL}. We report category-wise VQA performance (ACC) on MMLongBench-Doc and both VQA accuracy (ANLS) and evidence-grounding performance on the DUDE evidence subset, which contains 2,808 validation examples with ground-truth evidence-page and bounding-box annotations.}
    \label{tab:capability_analysis}
\end{table}

\subsection{Task-wise Capability Analysis}
\label{sec:task_wise_analysis}

We next analyze the downstream abilities induced by the two proxy tasks. Table~\ref{tab:capability_analysis} reports category-wise VQA performance on \emph{MMLongBench-Doc} and answer accuracy together with evidence-grounding performance on the \emph{DUDE} evidence subset. All models are post-trained on the same external corpus of 2k unlabeled PDFs as in Table~\ref{tab:main_result}. On \emph{MMLongBench-Doc}, \emph{Single}, \emph{Cross}, and \emph{Unans.} denote single-page, cross-page (i.e., multi-hop), and unanswerable questions, respectively. On the \emph{DUDE} evidence subset, we prompt both the base model and our post-trained models to output not only the final answer but also the predicted evidence page identifier and bounding box, and report answer accuracy together with \emph{Evidence Page Recall} (P.Recall) and \emph{Box Recall} at IoU@0.1/0.5.

The gains from the two proxy tasks are qualitatively different. The \emph{GPR} task mainly improves multi-page reasoning, boosting \emph{Cross} performance on \emph{MMLongBench-Doc} from 28.77 to 44.26—a substantial gain—and \emph{Overall} accuracy from \textcolor{black}{43.12} to 47.53. This is consistent with GPR's structure: recovering the original page order from a shuffled document requires repeated cross-page comparisons and long-range routing over the whole document, an inherently multi-hop process. By contrast, \emph{Unans.} drops sharply from 47.13 to 32.79, suggesting that GPR strengthens the tendency to organize and connect evidence across pages but provides little supervision for abstention; since the task is always answerable, it can bias the model toward forcing a structured explanation rather than refusing.

\begin{figure}[!htbp]
\centering
\captionsetup{font={small,color=reviewblue},labelfont={color=reviewblue}}

\begin{minipage}[t]{.485\linewidth}\vspace{0pt}
    \centering
    \includegraphics[width=\linewidth]{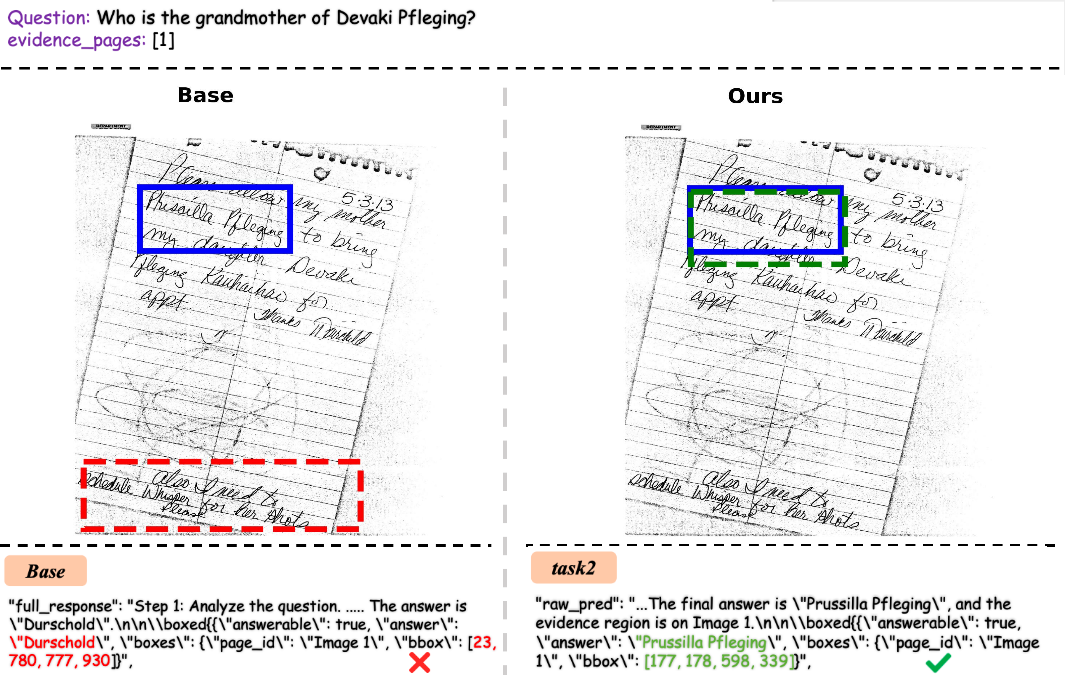}
    \caption{Base model vs. DocRLVR (Task \emph{VPL}) on a representative VQA grounding example.}
    \label{fig:vpl_case}
\end{minipage}\hfill%
\begin{minipage}[t]{.485\linewidth}\vspace{0pt}
    \centering
    \includegraphics[width=\linewidth]{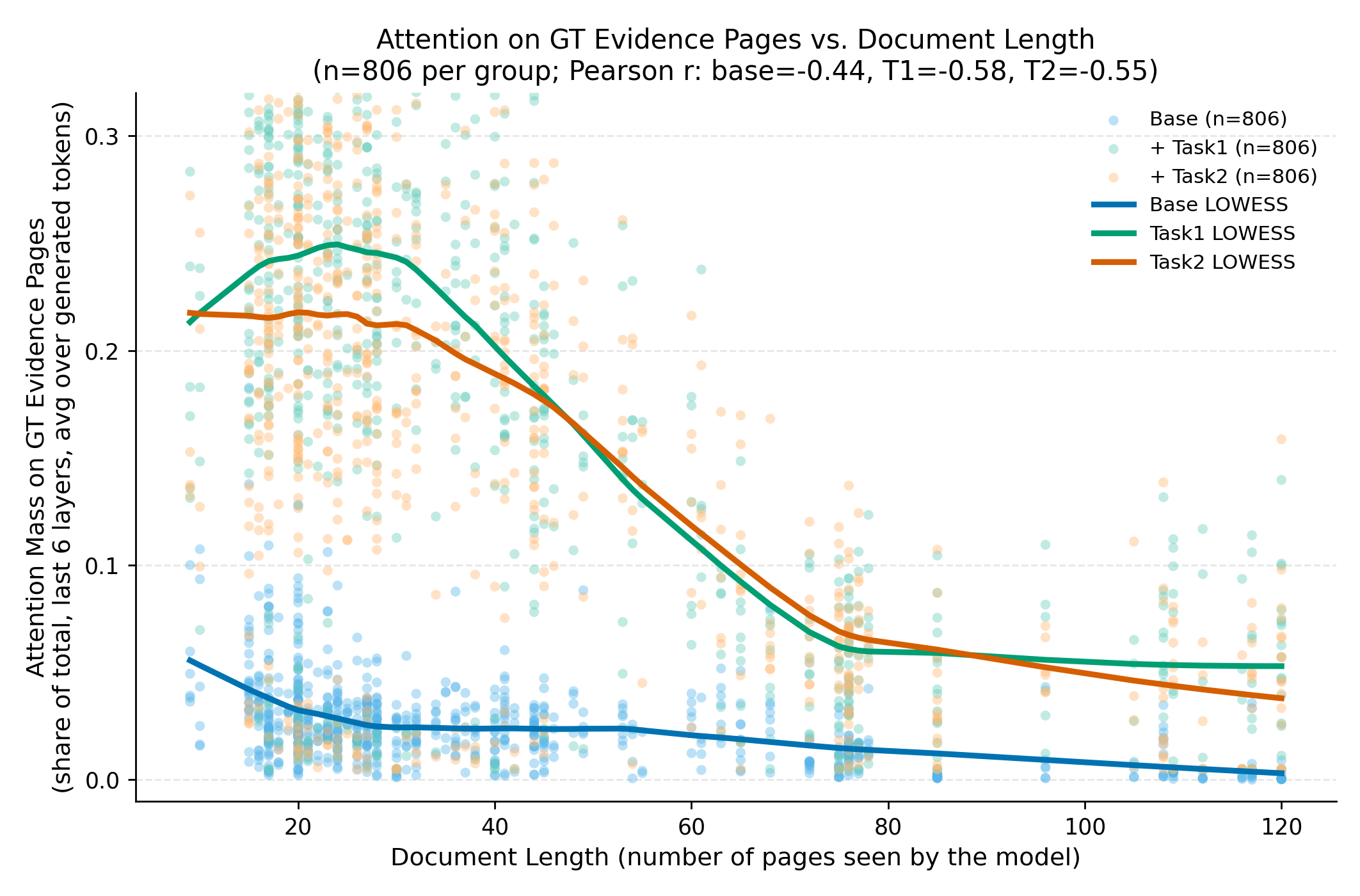}
    \caption{Base model vs. DocRLVR: attention to ground truth (GT) evidence pages as document length increases.}
    \label{fig:attn_vs_length}
\end{minipage}
\end{figure}

The \emph{VPL} task, by contrast, mainly improves fine-grained grounding and refusal, while also benefiting downstream QA. On the \emph{DUDE} evidence subset, it improves \emph{Page Recall} from 85.75 to 89.67, box recall at IoU@0.5 from 8.79 to 13.88, box recall at IoU@0.1 from 26.50 to 40.20, and ANLS from 53.64 to 57.81. Notably, VPL is never trained directly on QA evidence boxes; it only localizes the source of a visual query crop, yet this ability transfers to downstream QA grounding. A representative example of the VPL task is shown in Figure~\ref{fig:vpl_case}. VPL also improves \emph{Single} and \emph{Cross} performance on \emph{MMLongBench-Doc} (52.21 to 57.77 and 28.77 to 37.15), indicating that better local evidence alignment supports answer generation beyond grounding alone. Finally, \emph{Unans.} improves slightly (47.13 to 47.54), while removing negative samples reduces it to 41.39. Removing query augmentation or the box reward weakens grounding performance, and replacing GIoU with IoU reward degrades localization quality, consistent with the sparser learning signal of plain IoU.

\subsection{Why Does DocRLVR Help?}
\label{sec:attention_analysis}

To better understand how the two proxy tasks affect downstream document VQA, we analyze \emph{page-level attention} on the MMLongBench-Doc subset with annotated ground-truth evidence pages. Specifically, we aggregate attention from the last 6 decoder layers over generated tokens, and compute for each document page the total average attention mass it receives during decoding.

At the aggregate level, DocRLVR shifts attention toward relevant pages and away from irrelevant ones. On 806 annotated VQA samples, the base model assigns only 3.9\% attention mass to ground-truth evidence pages while allocating 14.4\% to irrelevant pages. Most attention remains on textual input and generated tokens during decoding. After DocRLVR post-training, attention on evidence pages increases to 7.6\% for \emph{Task 1} and 6.9\% for \emph{Task 2}, while attention on irrelevant pages decreases to 13.1\% and 10.1\%, respectively. Together, these results indicate a more evidence-focused page-level attention pattern after DocRLVR.

Figure~\ref{fig:attn_vs_length} shows that this effect becomes increasingly important as documents grow longer. The base model's attention to ground-truth evidence pages decays rapidly with document length and is nearly exhausted on very long inputs, whereas both proxy tasks substantially mitigate this collapse and maintain non-trivial attention on evidence pages even for 100+ page documents. We further analyze how attention is distributed across multiple evidence pages in Appendix C. For each multi-hop example, we compute the coefficient of variation (standard deviation divided by mean) of the attention masses assigned to its ground-truth evidence pages, and then average it within each hop group. The coefficient of variation consistently decreases after DocRLVR, for example, from 0.32 to 0.23 / 0.26 on 2-hop questions, from 0.42 to 0.30 / 0.33 on 3-hop questions, and from 0.51 to 0.37 / 0.42 on 4+ hop questions for \emph{Task 1} / \emph{Task 2}, indicating more balanced attention allocation across evidence pages.

\begin{figure}[!htbp]
    \centering
\captionsetup{font={small,color=reviewblue},labelfont={color=reviewblue}}
    \includegraphics[width=0.63\linewidth]{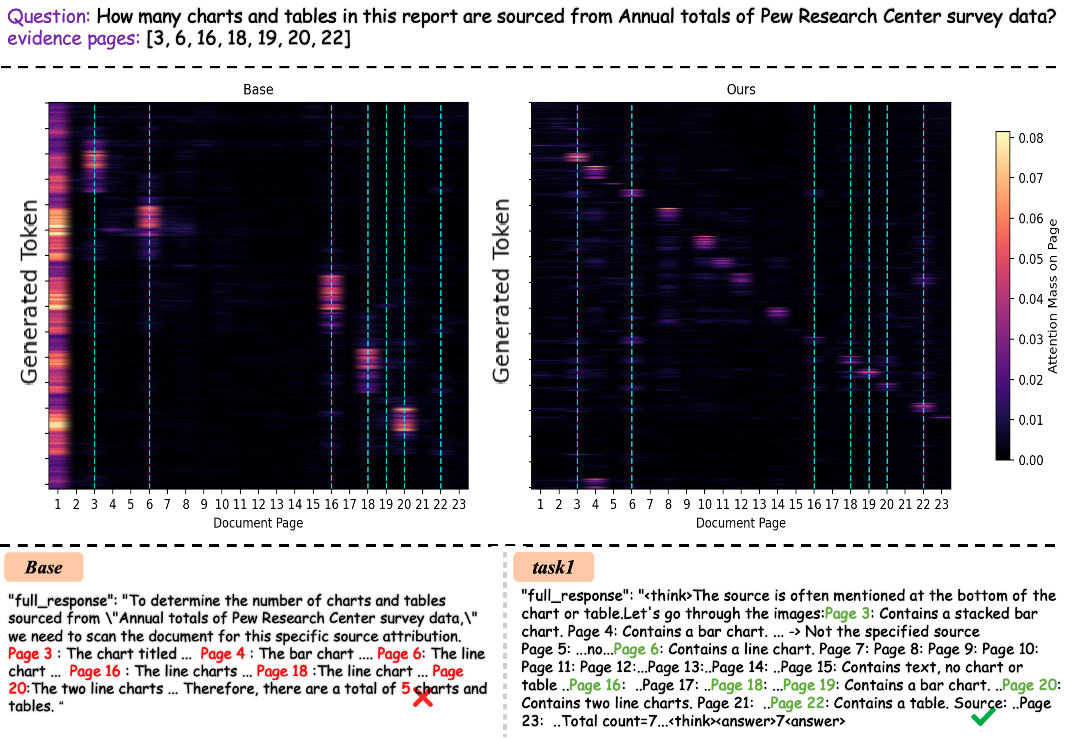}
    \caption{Base model vs. DocRLVR (Task \emph{GPR}) on a representative multi-hop VQA example.}
    \label{fig:attn_case}
\end{figure}

Figure~\ref{fig:attn_case} provides a representative example. For a cross-page counting question, the base model over-focuses on a few pages and misses part of the evidence pages, leading to an incorrect answer. By contrast, DocRLVR distributes attention more evenly across the required evidence pages and answers correctly. 

\subsection{Further Analysis of DocRLVR}

\rev{We further study three practical questions.} First, we ask whether \emph{Task 1} and \emph{Task 2} exhibit synergy. \rev{Appendix~D details the joint training strategies.} On \emph{MMLongBench-Doc}, the main findings are as follows: 1) simple data mixing produces a more balanced model, but limited gains: for example, a 1:3 mixture reaches 47.89 overall accuracy, still between \emph{Task 1} alone (47.53) and \emph{Task 2} alone (48.29). A likely reason is that naive mixing mainly averages the two training signals rather than making them reinforce each other. 2) By contrast, staged strategies are more effective: we first train one proxy task, then use the resulting model to mine moderate-difficulty samples for the other task \textcolor{black}{using pass@$k$ and continue training on 1,800 filtered samples from the second task together with 200 samples from the first task}. This yields consistent improvements of \textcolor{black}{1.47 to 3.52 points} over either single-task model on \emph{MMLongBench-Doc}, suggesting that complementarity emerges more clearly when one proxy first improves the model's routing or grounding ability before the other is introduced, although this comes at substantially higher inference cost during the data filtering.

Then, we study data scaling for both proxy tasks. \rev{We expand the unlabeled corpus from 2k to 20k documents and evaluate intermediate Qwen3-VL-8B checkpoints on \emph{MMLongBench-Doc} (Table~\ref{tab:data_scaling}).} \rev{Compared with the 2k setting, \emph{Task 1} rises from 51.19 to a peak of 52.66 at roughly 3k training samples, while \emph{Task 2} rises from 54.96 to 56.11 at roughly 12k samples. At roughly 20k samples, their accuracies are 52.35 and 54.51, respectively.} This suggests that larger-scale self-supervised post-training has real headroom, but more effective scaling likely requires better difficulty scheduling rather than more data alone.

Finally, we ask whether self-supervised document RL remains beneficial before downstream VQA RL. \rev{Starting from Qwen3-VL-4B trained on either proxy task with 2k unlabeled PDFs, we use pass@$k$ to select 2k DUDE VQA examples and run GRPO for one additional epoch. The second stage improves performance across all three benchmarks (Table~\ref{tab:orthogonality}). For example, VQA-RL after VPL raises LongDocURL accuracy from 54.32 to 56.15, while VQA-RL after GPR raises DUDE ANLS from 54.92 to 55.42.} This indicates that the two stages provide largely complementary supervision: self-supervised RL improves document-level navigation, grounding, and evidence aggregation, while VQA-centered RL further aligns these capabilities with the downstream answer objective.

\begin{table}[!htbp]\centering
\captionsetup{font={small,color=reviewblue},labelfont={color=reviewblue}}

\begin{minipage}[t]{.485\linewidth}\vspace{0pt}
    \centering
    \begin{fittable}
    \begin{tabular}{c cccc}
        \toprule
         & Single & Cross & Unans. & Acc \\
        \midrule
        \multicolumn{5}{l}{\textit{Base Model (Qwen3-VL-8B)}} \\
        - & 57.67 & 41.33 & 45.49 & 49.51 \\
        \midrule
        \multicolumn{5}{l}{\textit{DocRLVR: Global Page Reordering }} \\
        $\sim$ 3K & 59.75 & \textbf{46.27} & 48.36 & \textbf{52.66} \\
        $\sim$ 7K & 57.82 & 43.69 & 45.90 & 50.38 \\
        $\sim$ 11K & 58.80 & 46.05 & \textbf{50.41} & 52.62 \\
        $\sim$ 12K & 58.57 & 45.97 & 49.18 & 52.22 \\
        $\sim$ 20K & \textbf{60.18} & 44.24 & 49.18 & 52.35 \\
        \midrule
        \multicolumn{5}{l}{\textit{DocRLVR: Visual Patch Localization }} \\
        $\sim$ 3K & 57.15 & 44.99 & \textbf{61.07} & 53.73 \\
        $\sim$ 7K & 59.17 & 42.64 & 59.84 & 53.56 \\
        $\sim$ 11K & 59.67 & 44.23 & 57.38 & 53.86 \\
        $\sim$ 12K & \textbf{61.94} & 45.73 & \textbf{61.07} & \textbf{56.11} \\
        $\sim$ 20K & 58.02 & \textbf{45.88} & \textbf{61.07} & 54.51 \\
        \bottomrule
    \end{tabular}
    \end{fittable}
    \caption{Data scaling results of the proxy tasks on MMLongBench-Doc. The training instances are expanded to 20k documents.}
    \label{tab:data_scaling}
\end{minipage}\hfill
\begin{minipage}[t]{.485\linewidth}\vspace{0pt}
    \centering
    \begin{fittable}
    \begin{tabular}{l ccc}
        \toprule
        Configuration & MMLong & LongDoc & DUDE \\
        \midrule
        Base Model & 43.12 & 51.76 & 52.41 \\ \midrule
        DocRLVR (GPR) & 47.53 & 53.98 & 54.92 \\
        \quad $\hookrightarrow$ \textbf{+ VQA-RL} & \textbf{48.11} & \textbf{54.99} & \textbf{55.42} \\
        DocRLVR (VPL) & 48.29 & 54.32 & 54.47 \\
        \quad $\hookrightarrow$ \textbf{+ VQA-RL} & \textbf{48.67} & \textbf{56.15}  & \textbf{55.19} \\
        \bottomrule
    \end{tabular}
    \end{fittable}
    \caption{Results of sequential training with proxy tasks and VQA supervision.}
    \label{tab:orthogonality}
\end{minipage}
\end{table}

\FloatBarrier
\begin{samepage}
\section{Conclusion}

This paper presents DocRLVR, a self-supervised reinforcement learning framework that addresses the cost and transfer limitations of VQA-centered post-training and teacher distillation for long-document understanding. By formulating verifiable proxy tasks from intrinsic document structure, DocRLVR encourages the model to improve both cross-page evidence routing and fine-grained visual grounding. Extensive evaluations across diverse architectures show that this structural optimization yields consistent downstream improvements in multi-hop reasoning, spatial alignment, and refusal calibration. Ultimately, DocRLVR offers a scalable, distillation-free post-training paradigm for OCR-free multimodal document understanding. These results suggest that intrinsic document structure can serve as an effective supervision source for transferable long-document reasoning.

\end{samepage}
\section*{Acknowledgments}

\noindent This work is supported by the National Natural Science Foundation of China (Nos. 62225603 and 62406121) and the Natural Science Foundation of Hubei Province, China (No. 2024AFB189).

\setlength{\bibsep}{1.5pt}
\bibliographystyle{unsrtnat}
\begingroup
\let\auditbibitem\bibitem
\renewcommand{\bibitem}[2][]{\color{black}\auditbibitem[#1]{#2}%
  \ifstrequal{#2}{unicar2026}{\color{citationblue}}{}%
  \ifstrequal{#2}{guo2025deepseek}{\color{citationblue}}{}%
  \ifstrequal{#2}{visuriddles2025}{\color{black}}{}%
  \ifstrequal{#2}{insqa2026}{\color{black}}{}%
  \ifstrequal{#2}{autolink2026}{\color{black}}{}%
  \ifstrequal{#2}{appalaraju2023docformerv2}{\color{black}}{}%
  \ifstrequal{#2}{liu2025sleuth}{\color{black}}{}%
  \ifstrequal{#2}{xie2026ssl}{\color{black}}{}%
  \ifstrequal{#2}{feng2026docscope}{\color{black}}{}%
  \ifstrequal{#2}{meng2025mm}{\color{black}}{}%
  \ifstrequal{#2}{jain2025simpledoc}{\color{black}}{}%
  \ifstrequal{#2}{wu2025molorag}{\color{black}}{}%
  \ifstrequal{#2}{liu2021self}{\color{black}}{}%
  \ifstrequal{#2}{guo2025ssl4rl}{\color{black}}{}%
  \ifstrequal{#2}{sheng2024hybridflow}{\color{black}}{}}
\bibliography{aaai2027}
\endgroup

\clearpage
\beginappendix

\section{Implementation Details}
\label{app:implementation_details}

This section provides the full reward definitions, prompt templates, and implementation details of our method \textbf{\emph{DocRLVR}} for Task 1 (\emph{Global Page Reordering}) and Task 2 (\emph{Visual Patch Localization}). In particular, we detail the input construction, episode generation, reward computation, training data, reinforcement learning hyperparameters, and evaluation setup used in the main experiments. We further provide additional discussion on the validity conditions and transferability of the two proxy tasks. 

\subsection{Input Construction}
\label{app:input_construction}

For both Task 1 and Task 2, each document is first converted into a sequence of page images. For every page, we preserve the original aspect ratio and resize the image only when its longer side exceeds 800 pixels. Given the original width \(W\) and height \(H\), we define: 
\[
r=\min\left(1,\frac{800}{\max(W,H)}\right), 
\]
then the resized page size is: 
\[
W'=\lfloor rW \rfloor,
\qquad
H'=\lfloor rH \rfloor .
\]
Thus, the longer side of each resized page image is at most 800 pixels, while pages whose width and height are both below 800 pixels are kept unchanged.

Each page image is encoded by the vision encoder of the multimodal LLM backbone and then projected into visual tokens through the connection module. Therefore, each page corresponds to multiple visual tokens. Before the visual tokens of each page, we insert a short textual page identifier, such as \verb|"Image 1: "| or \verb|"Image 2: "|. The final model input is an interleaved image-text sequence consisting of the \emph{task prompt}, \emph{page identifiers}, \emph{page visual tokens}, and, for Task 2, the \emph{visual tokens of the query crop}. For Task 1, before constructing GPR episodes, we mask small header/footer regions where page numbers commonly appear using a simple position-based rule. This preprocessing does not use OCR, text recognition, or document-specific parsing, and is only intended to reduce reliance on explicit page-number cues.

\subsection{Prompt Format}
\label{app:prompt_format}

\begin{figure}[!htbp]\centering
\captionsetup{font={small,color=reviewblue},labelfont={color=reviewblue}}
\begin{minipage}[t]{.485\linewidth}\vspace{0pt}
\centering
\includegraphics[width=\linewidth]{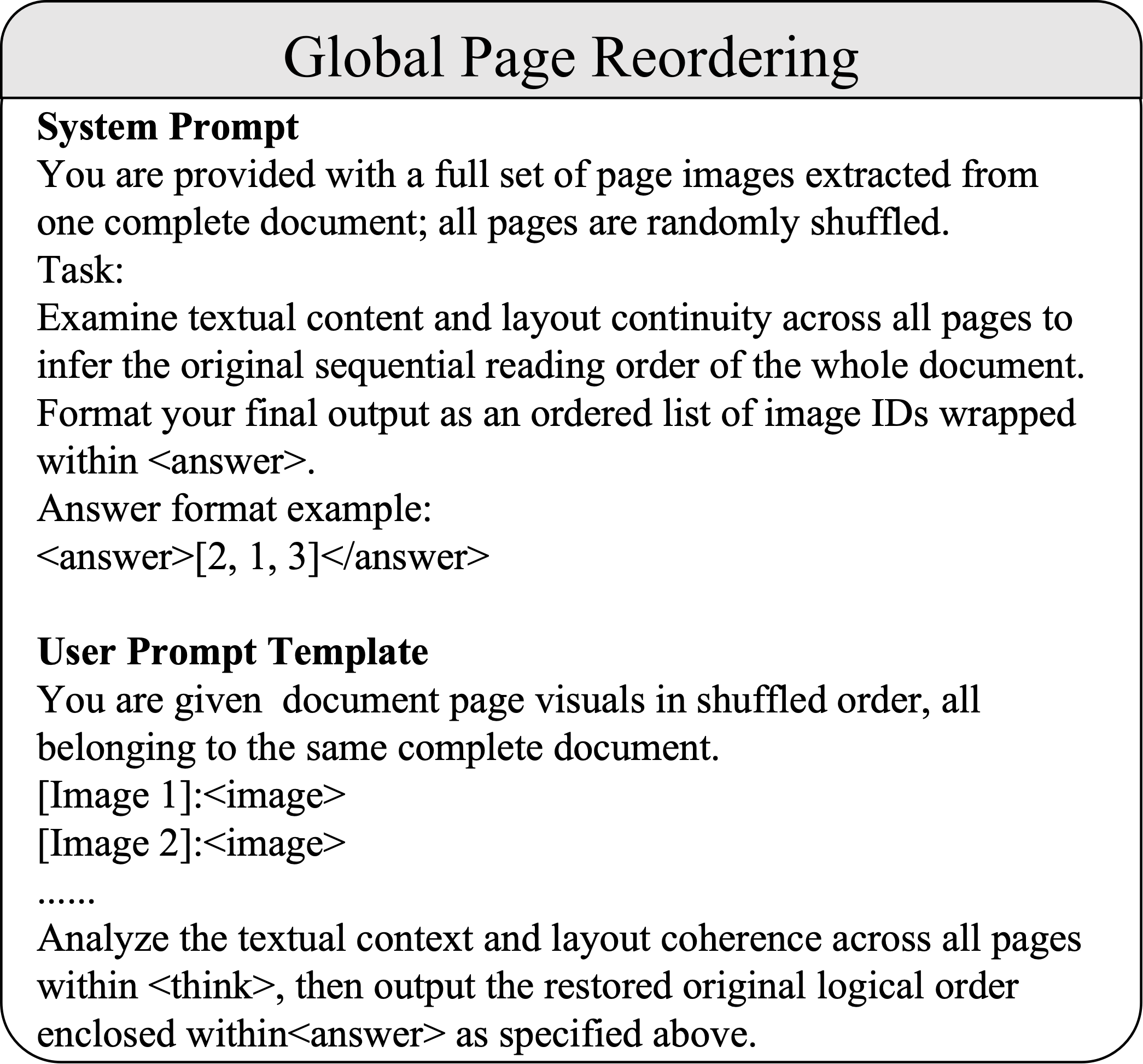}
\caption{Prompt template for Task 1 (\emph{GPR}).}
\label{fig:prompt_reorder}
\end{minipage}\hfill
\begin{minipage}[t]{.485\linewidth}\vspace{0pt}
\centering
\includegraphics[width=\linewidth]{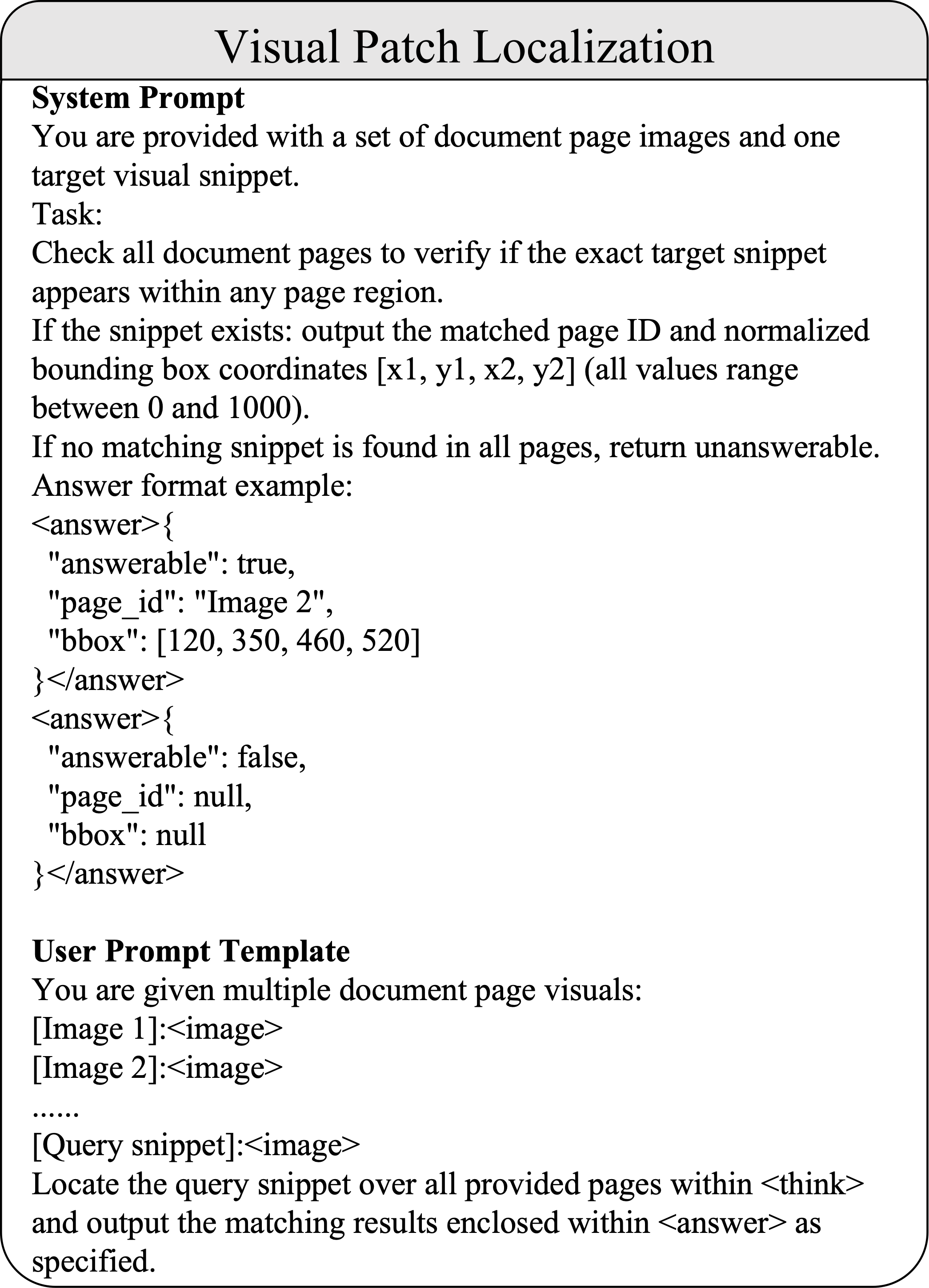}
\caption{Prompt template for Task 2 (\emph{VPL}).}
\label{fig:prompt_localize}
\end{minipage}
\end{figure}

For both Task 1 and Task 2, the model is asked to produce a response with a reasoning part and a final-answer part. Figures~\ref{fig:prompt_reorder} and~\ref{fig:prompt_localize} show the prompt templates for Task 1 and Task 2, respectively.

\subsection{Task 1: Global Page Reordering}
\label{app:task1_gpr}

\paragraph{Episode construction.}
Given an unlabeled document
\[
D=[\mathbf{I}_1,\ldots,\mathbf{I}_N],
\]
we sample a random permutation \(\sigma\) and present the shuffled document
\[
D^\sigma =
[
\mathbf{I}_{\sigma_1},
\ldots,
\mathbf{I}_{\sigma_N}
]
\]
to the model. Visible page identifiers are assigned after shuffling. Therefore, 
\verb|Image 1| denotes the first displayed page, namely \(\mathbf{I}_{\sigma_1}\), not necessarily the first original page. The target answer is the sequence of visible identifiers that restores the original document order:

\[
\mathbf{Y}_{\mathrm{ord}}^*
=
[j_1,\ldots,j_N],
\qquad
\sigma_{j_k}=k.
\]

Here, \(j_k\) is the visible identifier of the \(k\)-th page in the original document.

\paragraph{Reward.}
The format verifier first checks whether the response follows the required \emph{think-answer} structure and whether the answer block can be parsed as a valid list. If this check fails, the verifier assigns zero total reward. If it passes, we set \(R_{\mathrm{fmt}}=1\) and define the reward as: 
\[
R_{\mathrm{ord}}
=
\lambda_{\mathrm{fmt}}R_{\mathrm{fmt}}
+
\lambda_{\mathrm{em}}R_{\mathrm{em}}
+
\lambda_{\tau}R_{\tau}
+
\lambda_{\mathrm{adj}}R_{\mathrm{adj}}.
\]
The exact-match reward $R_{\mathrm{em}}$ is defined as:  
\[
R_{\mathrm{em}}
=
\mathbb{I}
[
\hat{\mathbf{Y}}_{\mathrm{ord}}
=
\mathbf{Y}_{\mathrm{ord}}^*
].
\]
The Kendall reward $R_{\tau}$ is obtained by mapping Kendall's \(\tau\)~\cite{abdi2007kendall} from \([-1,1]\) to \([0,1]\): 
\[
R_{\tau}
=
\frac{1}{2}
\left(
\frac{2(C-D)}{N(N-1)}+1
\right),
\]
where \(C\) and \(D\) denote the numbers of concordant and discordant page pairs. The adjacency reward $R_{\mathrm{adj}}$ (also bounded in \([0,1]\)) measures the fraction of correctly recovered adjacent page transitions:

\[
R_{\mathrm{adj}}
=
\frac{1}{N-1}
\sum_{i=1}^{N-1}
\mathbb{I}
[
(\hat{j}_i,\hat{j}_{i+1})
\in
\mathcal{A}^*
],
\]
where
\[
\mathcal{A}^*
=
\{
(j_k,j_{k+1})
\mid
1 \le k < N
\}.
\]

In the main experiments, we use

\[
\lambda_{\mathrm{fmt}}=0.1,\quad
\lambda_{\mathrm{em}}=0.1,\quad
\lambda_{\tau}=0.4,\quad
\lambda_{\mathrm{adj}}=0.4.
\]

\subsection{Task 2: Visual Patch Localization}
\label{app:task2_vpl}

\paragraph{Positive episode construction.}
For Task 2, we first sample a source page \(s\) from the document and then sample a rectangular crop from \(\mathbf{I}_s\). We sample the crop width from \(10 \% \) to \(50 \%\) of the page width and the crop height from \(5 \%\) to \(30 \% \) of the page height, followed by a uniformly sampled crop location. To avoid uninformative blank crops, the crop is retained only if its estimated background-pixel ratio is below 0.9. We estimate the page background color using simple image-level pixel statistics, without OCR, layout parsing, or document-specific heuristics. Specifically, we collect pixels from a border band occupying \(5\% \) of the page width or height, compute their median RGB value, and use it as the estimated background color. A pixel is considered background if its RGB \(\ell_\infty\) distance from this estimated color is smaller than \(\delta_{\mathrm{bg}}=15\) for 8-bit RGB images.

The retained crop is then augmented by lightweight visual perturbations, including random resizing/scaling, small in-plane rotation, mild blur, and additive image noise. These augmentations are applied only to the query crop, while the document page images remain unchanged. For positive instances, the source page remains visible in the input document.
The target answer is: 
\[
\mathbf{Y}_{\mathrm{loc}}^*
=
(z^*, i^*, \mathbf{b}^*),
\]
where \(z^*=\mathrm{true}\), \(i^*\) is the visible identifier of the source
page, and
\[
\mathbf{b}^*
=
(x_1^*, y_1^*, x_2^*, y_2^*)
\]
is the crop bounding box normalized to \([0,1000]\). The query-crop augmentations do not change the supervision target. The target box is defined on the unaugmented document page image used as model input, after the page-level resizing described in ~\S~\ref{app:input_construction}. Thus, for crop coordinates \((u_1,v_1,u_2,v_2)\) on the resized input page of size \(W'\times H'\), we compute
\[
x_1^*=\left\lfloor \frac{1000u_1}{W'} \right\rfloor,
\qquad
x_2^*=\left\lfloor \frac{1000u_2}{W'} \right\rfloor,
\]
\[
y_1^*=\left\lfloor \frac{1000v_1}{H'} \right\rfloor,
\qquad
y_2^*=\left\lfloor \frac{1000v_2}{H'} \right\rfloor.
\]
The final coordinates are clipped to \([0,1000]\).

\paragraph{Negative episode construction.}
We also create unanswerable instances to discourage an always-localize strategy. In the main experiments, answerable and unanswerable instances are sampled with an \(8{:}2\) ratio. For unanswerable instances, we use two negative construction strategies with equal probability. The first strategy is source-page removal, where we remove the source page from the visible document and re-index the remaining pages. The second strategy is cross-document mismatch, where the query crop is paired with a different visible document, equivalently replacing the visible document while keeping the current query crop. For all unanswerable instances, the target answer is:
\[
\mathbf{Y}_{\mathrm{loc}}^*
=
(\mathrm{false}, \mathrm{null}, \mathrm{null}).
\]

\paragraph{Reward.}
If the required answer block cannot be extracted or parsed as a JSON object with the required fields, the verifier assigns zero total reward. For well-formed outputs, we set \(R_{\mathrm{fmt}}=1\).  For positive instances, the reward is defined as: 
\[
R_{\mathrm{loc}}^+
=
\lambda_{\mathrm{fmt}}R_{\mathrm{fmt}}
+
\lambda_{\mathrm{ans}}R_{\mathrm{ans}}
+
\lambda_{\mathrm{img}}R_{\mathrm{img}}
+
\lambda_{\mathrm{box}}\widetilde{R}_{\mathrm{box}}.
\]
The answerability and image rewards are: 
\[
R_{\mathrm{ans}}
=
\mathbb{I}[\hat{z}=z^*],
\qquad
R_{\mathrm{img}}
=
\mathbb{I}[\hat{i}=i^*].
\]
The box reward is applied only when the predicted image identifier is correct:
\[
\widetilde{R}_{\mathrm{box}}
=
\mathbb{I}[\hat{i}=i^*]\,
R_{\mathrm{box}}.
\]
The box reward is the mapped GIoU: 
\[
R_{\mathrm{box}}
=
\frac{\mathrm{GIoU}(\hat{\mathbf{b}},\mathbf{b}^*)+1}{2},
\]
For negative instances, we defined the reward as: 
\[
R_{\mathrm{loc}}^-
=
\lambda_{\mathrm{fmt}}R_{\mathrm{fmt}}
+
\lambda_{\mathrm{ref}}R_{\mathrm{ref}},
\]
where
\[
R_{\mathrm{ref}}
=
\mathbb{I}
[
\hat{z}=\mathrm{false}
\land
\hat{i}=\mathrm{null}
\land
\hat{\mathbf{b}}=\mathrm{null}
].
\]

In the main experiments, we use

\[
\lambda_{\mathrm{fmt}}=0.1,\quad
\lambda_{\mathrm{ans}}=0.3,\quad
\lambda_{\mathrm{img}}=0.3,
\]
\[
\lambda_{\mathrm{box}}=0.3,\quad
\lambda_{\mathrm{ref}}=0.9.
\]

\subsection{Group Relative Policy Optimization}
\label{app:rl}

For both Task 1 and Task 2, an unlabeled document is converted into a self-supervised episode \((\mathbf{X},\mathbf{Y}^*)\). Given the input \(\mathbf{X}\), the policy samples \(K\) responses. Each response is scored by the deterministic verifier of the corresponding task. The reward is assigned to the whole sampled response, although it is computed only from the parsed answer block.

We use \emph{Group Relative Policy Optimization} (GRPO)~\cite{shao2024deepseekmath} for \emph{Reinforcement Learning} (RL). For a group of \(K\) sampled responses, rewards are normalized into relative advantages:

\[
A^{(k)}
=
\frac{
r^{(k)}-\operatorname{mean}(\mathbf{r})
}{
\operatorname{std}(\mathbf{r})+\epsilon
},
\]

where

\[
\mathbf{r}=[r^{(1)},\ldots,r^{(K)}].
\]

The policy is optimized with the standard clipped objective and a KL penalty to the reference policy:

\[
\mathcal{J}_{\mathrm{GRPO}}
=
\mathbb{E}
\left[
\frac{1}{K}
\sum_{k=1}^{K}
L^{(k)}
-
\beta D_{\mathrm{KL}}
\right]
\]

\[
L^{(k)}
=
\min
\left(
\rho^{(k)}A^{(k)},
\operatorname{clip}
(
\rho^{(k)},1-\epsilon,1+\epsilon
)
A^{(k)}
\right).
\]

Unless otherwise specified, Task 1 and Task 2 are trained separately, and both tasks use the same training pipeline and corpus and differ only in their episode generators and verifiers. 

\subsection{Training Data and Hyperparameters}
\label{app:data_hyperparameters}

\paragraph{Training data.}

The main self-supervised corpus contains 2k unlabeled PDF documents. It is
constructed from four sources: pdfa-eng-wds on Hugging Face\footnote{\url{https://huggingface.co/datasets/pixparse/pdfa-eng-wds}}, 
arXiv papers\footnote{\url{https://arxiv.org/}}, 
\emph{NBER} working papers\footnote{\url{https://www.nber.org/papers}}, 
and \emph{World Bank Reports}\footnote{\url{https://documents.worldbank.org/}}. The source proportions are 80\%, 10\%, 5\%, and 5\%, respectively. We use only publicly accessible documents from these sources and follow the access terms of the corresponding repositories. We perform document-level deduplication against all downstream evaluation benchmarks. We retain documents with 2 to 15 pages. For the controlled comparison with VQA-centered post-training, we construct another corpus of 2k documents from the DUDE training split. The same document set is used for all methods in that comparison. VQA-centered baselines use the associated DUDE QA supervision, whereas DocRLVR discards all VQA labels and uses only the raw page images to construct self-supervised Task 1 and Task 2 episodes.

\begin{table}
\centering
\captionsetup{font={small,color=reviewblue},labelfont={color=reviewblue}}
\small
\begin{fittable}
\begin{tabular}{lc}
\toprule
Hyperparameter & Value \\
\midrule
Global batch size & 32 \\
Group size \(K\) & 8 \\
Sampling temperature & 1.0 \\
Top-\(p\) & 1.0 \\
Peak actor learning rate & \(1\times10^{-6}\) \\
Learning-rate schedule & Linear warmup + constant \\
Warmup steps & 200 \\
Optimizer & AdamW \\
Weight decay & 0.01 \\
KL coefficient \(\beta\) & 0.005 \\
Optimization epochs per batch & 1 \\
Mini-batch size & 8 \\
Max grad norm & 1.0 \\
Maximum prompt length & 32k tokens \\
Maximum response length & 4096 tokens \\
Precision & bf16 \\
Training epochs & 1 \\
GPUs & 8 A100-80GB \\
\bottomrule
\end{tabular}
\end{fittable}
\caption{GRPO hyperparameters used in the main experiments.}
\label{tab:rl_hyperparameters}
\end{table}

\paragraph{Hyperparameters.}
All reinforcement learning experiments are implemented with the verl framework. The main hyperparameters are listed in Table~\ref{tab:rl_hyperparameters}. We keep the model architecture unchanged and apply DocRLVR as post-training only,
with all model parameters updated during post-training. 

\subsection{Evaluation}
\label{app:evaluation}

For downstream multi-page document VQA evaluation, we use the default chat-style prompt of each backbone and provide all document pages as visual inputs. Unless otherwise specified, the base model and all post-trained variants are evaluated under exactly the same inference configuration, including the same prompt format, the same visual inputs, and the same decoding setup. In particular, we use deterministic decoding with temperature \textbf{$0$} for all models and all benchmarks, so repeated decoding of the same input yields identical outputs. This ensures that performance differences are attributable to post-training rather than inference-time sampling variance. We do not use any OCR, retrieval module, external parser, or agentic test-time pipeline during evaluation.

For MMLongBench-Doc~\cite{ma2024mmlongbench} and LongDocURL~\cite{deng2025longdocurl}, we follow the official two-stage evaluation protocol: free-form model responses are first converted into short answers by the official, LLM-based extraction procedure and then scored using the benchmark-specific rule-based metrics. For DUDE~\cite{van2023document}, MPDocVQA~\cite{Rub2023Hierarchical}, and SlideVQA~\cite{tanaka2023slidevqa}, we follow the official evaluation scripts and report ANLS or token-level F1 as described in the main paper.

\subsection{Validity Conditions for Proxy Tasks}
\label{app:why_proxy_tasks_work}

A proxy task provides a useful training signal only when its target is well defined from the document images themselves. We therefore construct the two tasks under simple validity conditions: for \emph{Global Page Reordering}, the pages should belong to a naturally ordered document; for \emph{Visual Patch Localization}, the query patch should be visually identifiable within the visible document.

\paragraph{Task 1: Global Page Reordering.}
For \emph{GPR}, the target order should reflect a real document order rather than an arbitrary permutation. We therefore construct GPR episodes from continuous documents, such as arXiv papers, reports, manuals, and slide decks, instead of random collections of unrelated pages. In these documents, page order is supported by content and layout continuity, including discourse flow, section structure, figure/table continuation, repeated headers, layout progression, and topic transitions.

We also reduce reliance on explicit page-number cues. Before constructing GPR episodes, we mask small header/footer regions where page numbers commonly appear using a simple position-based rule. This procedure does not use OCR, text recognition, or document-specific parsing. The purpose is not to remove all possible ordering cues, but to avoid making the task depend primarily on visible page numbers and to encourage the model to use broader document content and layout signals.

\paragraph{Task 2: Visual Patch Localization.}
For \emph{VPL}, the query patch should correspond to an identifiable region in the visible document. If a crop is too small, nearly blank, or contains only very common visual content, then multiple regions may be plausible matches, and the reward would become ambiguous.

We reduce this ambiguity through the episode construction. We sample moderately sized patches, filter out near-blank crops, and apply lightweight geometric and photometric augmentations to the query crop. These choices make the patch identifiable while preventing the task from being solved by exact pixel matching alone. We also include negative instances, where the queried patch is absent from the visible document, so that the model learns to distinguish localization from absence detection.

\subsection{Why Do the Proxy Tasks Transfer?}

We view OCR-free multi-page document VQA as more than answer generation over a long visual context. \emph{Its central difficulty is an evidence-access problem: the model must organize the document, route attention across pages, identify where relevant evidence is likely to reside, and only then synthesize or refuse an answer.} In this sense, the final textual answer is only the last stage of the computation. The harder and more transferable part lies earlier: constructing a usable document-level representation and performing query-conditioned access to the right pages and regions under long-context visual input.

From this perspective, the two proxy tasks target two complementary bottlenecks of the downstream problem. \emph{Global Page Reordering} trains the model to recover global structure from page-level continuity cues, which encourages document-level organization, cross-page comparison, and long-range routing. \emph{Visual Patch Localization}, in contrast, trains the model to perform query-conditioned evidence access: given a query-like signal, the model must search over multiple pages, identify the relevant page, ground the evidence to a local region, and determine when no valid match exists. \emph{Together, the two tasks can be viewed as supervising a coarse-to-fine evidence access procedure: first organize and traverse the document globally, then align a query to specific local evidence.} These capabilities are not tied to a particular answer vocabulary or benchmark annotation format; they are generic subroutines required by many document VQA instances.

This also helps explain why document-centered proxy supervision can transfer better than supervision defined purely on final VQA answers. In long-document settings, answer labels often under-specify the latent reasoning process: the same short answer may be reached through different evidence pages, different grounding choices, or even shallow dataset-specific shortcuts. As a result, answer-centered post-training can improve performance on matched tasks while learning behaviors that are less stable across domains. By contrast, our proxy tasks supervise intermediate capabilities that are more invariant to the surface form of the downstream question, namely \emph{document-level routing} and \emph{query-conditioned grounding}. These are useful even when the downstream question distribution, answer style, or document source changes, because they address the access problem that remains common across OCR-free multi-page document VQA.

We emphasize that this is an interpretive account rather than a formal proof. Our claim is not that shortcut learning is impossible, nor that these proxy tasks exhaust all capabilities needed for document VQA. Rather, the argument is that they place learning pressure on two of the most fundamental and transferable sub-problems in OCR-free multi-page document understanding, without requiring VQA labels or teacher-generated traces.

\section{Comparison with Broader Baselines}
\label{sec:appendix_broader_baselines}

To complement the comparisons in the main paper, in this section, we compare \textbf{\emph{DocRLVR}} against a broader set of multi-page document VQA systems on two benchmarks, \emph{MMLongBench-Doc} and \emph{LongDocURL}. All methods use \emph{Qwen3-VL-8B}~\cite{qwen2025qwen3vl} as the backbone. The \textbf{\emph{DocRLVR}} results reported here are taken directly from Table~2 of the main paper.

\begin{table}[!htbp]
    \centering
\captionsetup{font={small,color=reviewblue},labelfont={color=reviewblue}}
    \small
    \begin{fittable}
    \begin{tabular}{l cccc ccc}
        \toprule
        \multirow{2}{*}{Method} & \multicolumn{4}{c}{MMLongBench-Doc (Acc)} & \multicolumn{3}{c}{LongDocURL (Acc)} \\
        \cmidrule(lr){2-5} \cmidrule(lr){6-8}
        & Single & Cross & Unans. & Overall & Single & Cross & Overall \\
        \midrule
        \multicolumn{8}{l}{\textit{Base Model (Direct Inference)}} \\
        \quad Qwen3-VL-8B & 57.67 & 41.33 & 45.49 & 49.51 & 59.59 & 59.02 & 59.29 \\
        \midrule
        \multicolumn{8}{l}{\textit{OCR-based Systems}} \\
        \quad BM25~\cite{bm25}* & 21.74 & 8.82 & 85.66 & 31.16 & - & - & - \\
        \quad ColBERTv2~\cite{santhanam2022colbertv2}* & 18.70 & 9.70 & \textbf{87.30} & 30.56 & 30.08 & 33.27 & 31.74 \\
        \midrule
        \multicolumn{8}{l}{\textit{VRAG Systems}} \\
        \quad M3DocRAG~\cite{cho2024m3docrag}$\dagger$ & 50.40 & 24.87 & 48.64 & 45.90 & - & - & 54.59 \\
        \quad MoLoRAG~\cite{wu2025molorag}$\dagger$ & - & - & 51.67 & 48.75 & - & - & 57.57 \\
        \midrule
        \multicolumn{8}{l}{\textit{multi-agent systems}} \\
        \quad MDocAgent~\cite{han2025mdocagent}$\dagger$ & - & - & 49.71 & 47.82 & - & - & 53.11 \\
        \quad MAGE-RAG~\cite{zuo2026magerag}* & 60.22 & 34.70 & 68.03 & 53.26 & 58.44 & 47.69 & 52.75 \\
        \quad MARDoc~\cite{chen2026mardoc} & 61.60 & 43.80 & 69.10 & 52.70 & - & - & - \\
        \quad SLEUTH~\cite{liu2025sleuth}$\dagger$ & - & - & 67.38 & 52.77 & - & - & 59.96 \\
        \midrule
        \multicolumn{8}{l}{\textit{Document-Centered Self-Supervised (Ours)}} \\
        \quad  DocRLVR (Task 1: GPR) & 59.89 & \textbf{47.42} & 39.93 & 52.61 & 61.05 & \textbf{62.19} & 61.41 \\
        \quad  DocRLVR (Task 2: VPL) & \textbf{63.44} & 45.30 & 45.03 & \textbf{54.14} & \textbf{63.86} & 59.88 & \textbf{61.76} \\
        \bottomrule
    \end{tabular}
    \end{fittable}
    \caption{Comparison of \textbf{\emph{DocRLVR}} against broader document-VQA baselines on \emph{MMLongBench-Doc} and \emph{LongDocURL}. All methods use the \emph{Qwen3-VL-8B} backbone. The two \textbf{\emph{DocRLVR}} variants reported in this table follow the controlled setting in the main paper, where post-training is conducted on the 2k-document corpus constructed from the \emph{DUDE} training split. \textcolor{black}{Asterisks (*) and daggers (†) denote results reported by MAGE-RAG~\cite{zuo2026magerag} and SLEUTH~\cite{liu2025sleuth}, respectively. MARDoc results are from Chen et al.~\cite{chen2026mardoc}.} Dashes indicate results that are unavailable or not reported in the corresponding source.}
    \label{tab:appendix_broader_baselines}
\end{table}

Based on their system design, the compared methods can be broadly grouped into three categories. \textbf{OCR-based systems} convert page images into text and then perform retrieval and reading in text space. \textbf{RAG-style systems with multimodal page retrievers} use the text query to retrieve a small set of relevant pages, often with page-level multimodal retrievers, and then answer based on the filtered visual context. \textbf{Multi-agent systems} explicitly decompose inference into multiple stages, such as planning, retrieval, and reading.

Table~\ref{tab:appendix_broader_baselines} shows that OCR-based systems perform poorly overall, especially on visually grounded and cross-page questions. This pattern is consistent with the loss of visual and structural information when document pages are reduced to text. RAG-style systems improve over OCR-based systems in several settings, but their weakness is more visible on \emph{Cross} questions than on \emph{Single} questions. This suggests that retrieving a small set of pages from a text query is often sufficient for single-page evidence lookup, but is less reliable when the answer requires multi-hop reasoning across multiple pages. In such cases, early retrieval errors or incomplete page recall can break the evidence chain before answer generation. Multi-agent systems partially alleviate this issue by explicitly decomposing planning, retrieval, and reading, and therefore achieve stronger cross-page performance in some settings. However, they typically rely on multi-stage interactions and repeated model calls at inference time.

In contrast, \textbf{\emph{DocRLVR}} internalizes document-level routing and fine-grained visual grounding directly into the backbone through self-supervised reinforcement learning, without relying on external OCR, page retrieval, or agentic orchestration at inference time. \textbf{\emph{DocRLVR}} (\emph{Task 2: VPL}) achieves overall scores of $54.14$ on \emph{MMLongBench-Doc} and $61.76$ on \emph{LongDocURL}, while \textbf{\emph{DocRLVR}} (\emph{Task 1: GPR}) reaches $52.61$ and $61.41$, respectively. On MMLongBench-Doc, \textbf{\emph{DocRLVR}} also remains substantially stronger on multi-hop questions than the compared OCR-based and retrieval-augmented baselines, which is consistent with the view that its gains come not only from better page selection, but from stronger multi-page evidence routing and composition.

\section{Page-Level Attention Allocation Analysis}
\label{sec:appendix_c_attention}

This section analyzes how DocRLVR improves document understanding from a page-level attention perspective. We conduct the analysis on 806 samples with evidence-page annotations from MMLongBench-Doc. Using Qwen3-VL-4B~\cite{qwen2025qwen3vl} as the base model, we focus on two main questions:
\begin{itemize}
    \item \emph{Does DocRLVR allocate more attention to ground-truth evidence pages?}
    \item \emph{Does it distribute attention more evenly across the necessary evidence pages in multi-hop settings?}
\end{itemize}
As a complementary analysis, we also report how model performance changes with document length.

\subsection{Attention Measurement and Metrics}
\label{subsec:attention_computation}

\begin{figure}[!htbp]
    \centering
\captionsetup{font={small,color=reviewblue},labelfont={color=reviewblue}}
    \includegraphics[width=0.63\linewidth]{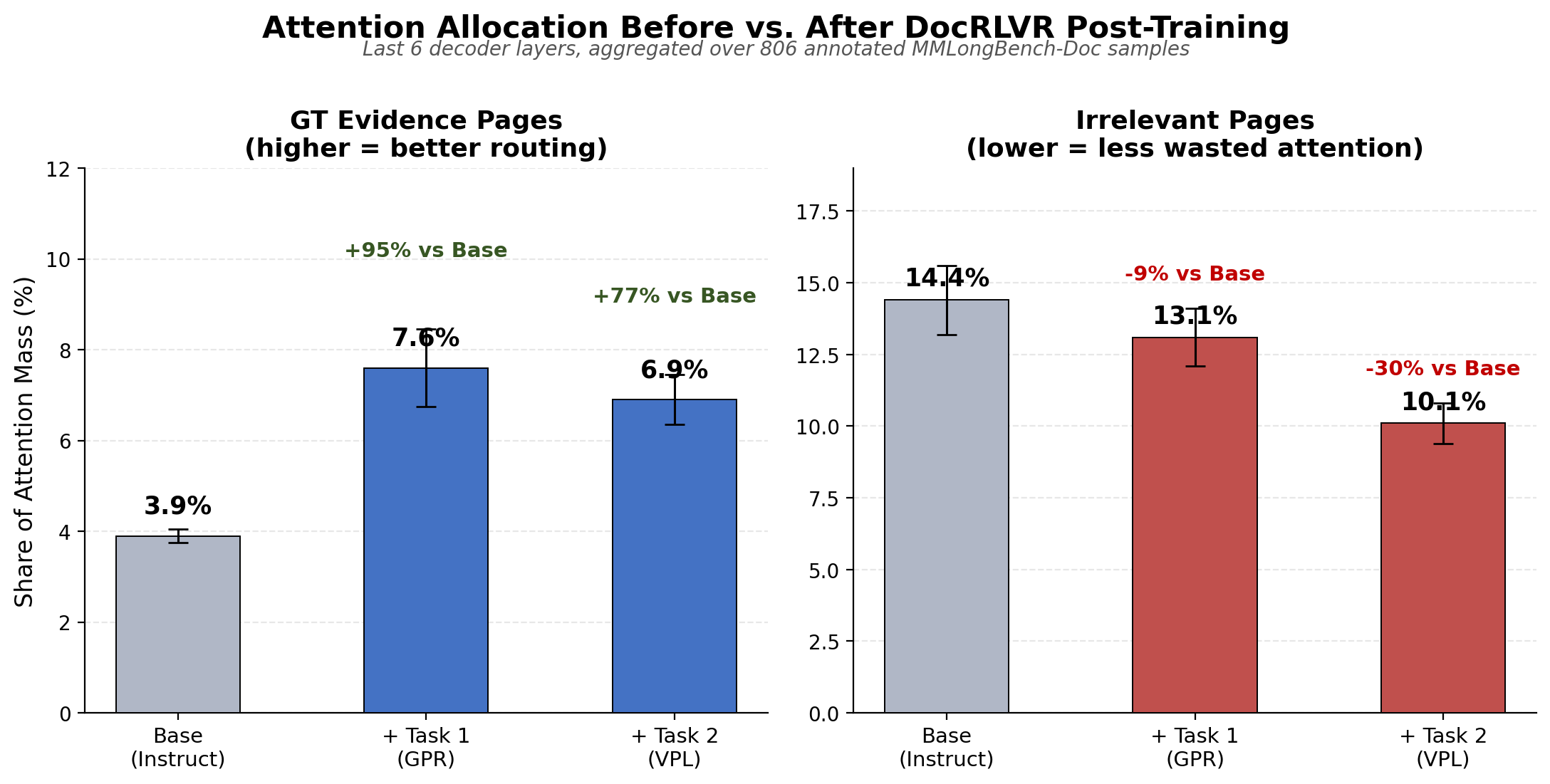}
    \caption{Attention allocation between ground-truth evidence pages and irrelevant pages.}
    \label{fig:attention_allocation_bar}
\end{figure}

To trace the reasoning process, we extract the raw attention matrices during autoregressive decoding. Let $A^{(l, h)} \in \mathbb{R}^{T_{\mathrm{gen}} \times T_{\mathrm{ctx}}}$ denote the attention probability matrix at decoder layer $l$ and attention head $h$. We aggregate the attention weights across the final $K$ layers ($K=6$) and all $H$ heads:
\begin{equation}
    \bar{A}_{u,v} = \frac{1}{K \cdot H} \sum_{l=L-K+1}^L \sum_{h=1}^H A_{u,v}^{(l, h)}.
\end{equation}
The contextual relevance score $w_v$ for context token $v$ is then defined as the average of these aggregated weights over the generated trajectory:
\begin{equation}
    w_v = \frac{1}{T_{\mathrm{gen}}} \sum_{u=1}^{T_{\mathrm{gen}}} \bar{A}_{u,v}.
\end{equation}
Each document page $p$ corresponds to a subset of visual tokens $\mathcal{V}_p$. We define the attention mass assigned to page $p$ as the sum of scores over this subset:
\begin{equation}
    \mathcal{M}(p) = \sum_{v \in \mathcal{V}_p} w_v.
\end{equation}

For multi-hop questions with a ground-truth evidence page set $\mathcal{P}_{\mathrm{gt}}$ ($|\mathcal{P}_{\mathrm{gt}}| \ge 2$), we measure the balance of attention using the coefficient of variation (CV). We compute the mean $\mu$ and standard deviation $\sigma$ of the attention mass across these evidence pages:
\begin{equation}
    \mu = \frac{1}{|\mathcal{P}_{\mathrm{gt}}|} \sum_{p \in \mathcal{P}_{\mathrm{gt}}} \mathcal{M}(p), \quad \sigma = \sqrt{\frac{1}{|\mathcal{P}_{\mathrm{gt}}|} \sum_{p \in \mathcal{P}_{\mathrm{gt}}} (\mathcal{M}(p) - \mu)^2}.
\end{equation}
The coefficient of variation is:
\begin{equation}
    \mathrm{CV} = \frac{\sigma}{\mu}.
\end{equation}
A lower coefficient of variation indicates more balanced evidence gathering across multiple pages.

\begin{figure}[!htbp]\centering
\captionsetup{font={small,color=reviewblue},labelfont={color=reviewblue}}
\begin{minipage}[t]{.485\linewidth}\vspace{0pt}
    \centering
    \includegraphics[width=\linewidth]{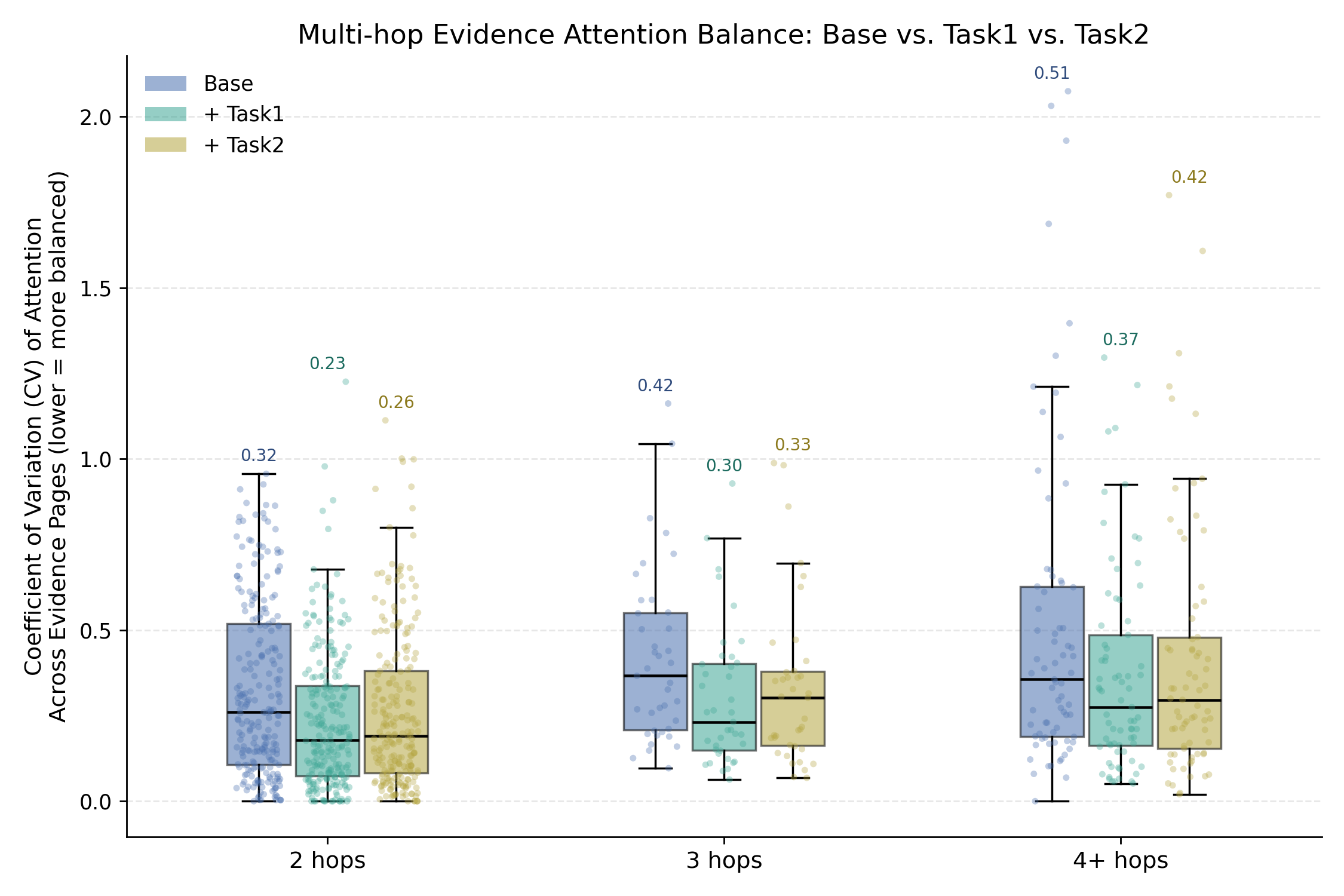}
    \caption{Coefficient of variation of attention allocation across ground-truth evidence pages.}
    \label{fig:cv_boxplot}
\end{minipage}\hfill
\begin{minipage}[t]{.485\linewidth}\vspace{0pt}
    \centering
    \includegraphics[width=\linewidth]{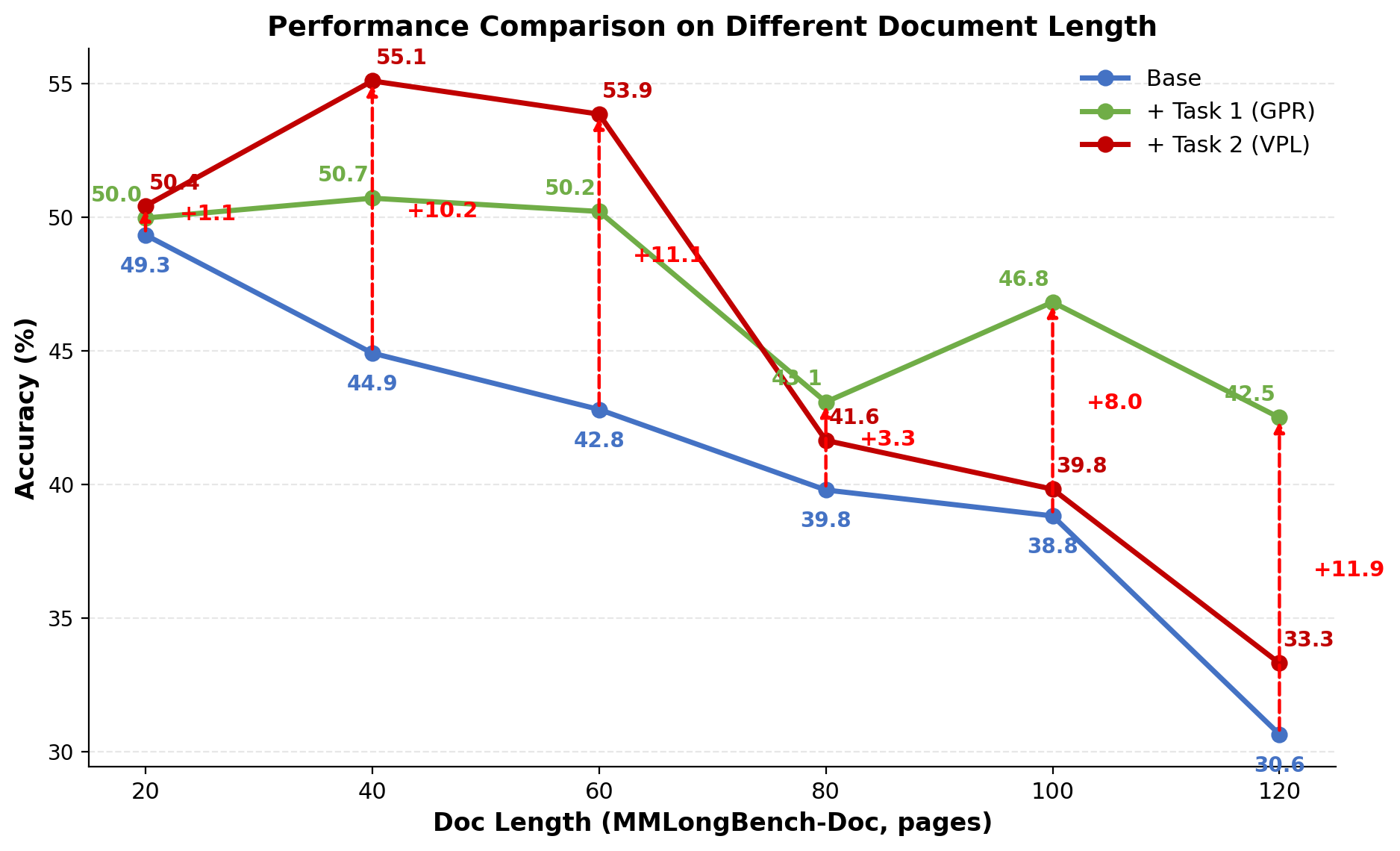}
    \caption{Performance comparison across different document lengths.}
    \label{fig:acc_vs_doclength}
\end{minipage}
\end{figure}

\subsection{Empirical Results}
\label{subsec:empirical_dynamics}

Figure~\ref{fig:attention_allocation_bar} summarizes the page-level attention allocation of the models. The base model assigns only $3.9\%$ of the total attention mass to ground-truth evidence pages, while allocating $14.4\%$ to irrelevant pages. After post-training with DocRLVR, the attention mass on evidence pages increases to $7.6\%$ for Task~1 and $6.9\%$ for Task~2, while the attention mass on irrelevant pages decreases to $13.1\%$ and $10.1\%$, respectively. This pattern suggests that DocRLVR shifts attention toward relevant evidence pages while reducing wasted attention on unrelated pages.

Figure~\ref{fig:cv_boxplot} further examines how attention is distributed across multiple evidence pages. As the number of hops increases, the base model exhibits less balanced evidence allocation, with a higher summary CV statistic on 4+ hop questions. In contrast, both Task~1 and Task~2 yield lower CV values in the same regime, indicating a more balanced distribution of attention across the required evidence pages. This trend is consistent with better coverage of all required evidence pages in multi-hop questions, rather than over-concentrating attention on only one of them. This is also consistent with the case study in Figure~4 of the main paper, which shows that the backbone model can answer multi-hop questions incorrectly when it fails to attend to some of the required evidence pages.

As a complementary analysis, Figure~\ref{fig:acc_vs_doclength} reports model accuracy across different document lengths. The base model degrades substantially as the context becomes longer, dropping from $49.3$ at 20 pages to $30.6$ at 120 pages. Both DocRLVR variants remain more robust, although their gains differ by length regime. Task~2 (VPL) yields larger improvements on medium-length documents, reaching $55.1$ at 40 pages and $53.9$ at 60 pages, whereas Task~1 (GPR) is more robust on very long documents, achieving $46.8$ at 100 pages and $42.5$ at 120 pages. This difference is consistent with the features of the two proxy tasks: the visual patch localization task primarily strengthens query-conditioned local grounding, while the global page reordering task more directly improves global document organization and long-range page routing.

\captionsetup{font={small,color=reviewblue},labelfont={color=reviewblue}}

\section{Curriculum-Based Fusion of Proxy Tasks}
\label{sec:appendix_d_synergy}

We study whether the two proxy tasks, \emph{Global Page Reordering} (GPR) and \emph{Visual Patch Localization} (VPL), can be fused into a single model that combines stronger long-document reasoning with stronger fine-grained grounding. To this end, we compare isolated training, simple joint data mixing, and curriculum-based joint optimization.

\begin{table}[!htbp]
    \centering
\captionsetup{font={small,color=reviewblue},labelfont={color=reviewblue}}
    \begin{fittable}
    \begin{tabular}{l cccc cccc}
        \toprule
        \multirow{2}{*}{Optimization Strategy} & \multicolumn{4}{c}{MMLongBench-Doc (Acc)} & \multicolumn{4}{c}{DUDE (Evidence Subset)} \\
        \cmidrule(lr){2-5} \cmidrule(lr){6-9}
        & Single & Cross & Unans. & Overall & P. Recall & IoU@0.5 & IoU@0.1 & ANLS \\
        \midrule
        Base (Qwen3-VL-4B) & 52.21 & 28.77 & 47.13 & 43.12 & 85.75 & 8.79 & 26.50 & 53.64 \\
        \midrule
        \multicolumn{9}{l}{\textit{Isolated Training}} \\
        \quad DocRLVR (Task 1: GPR) & 57.35 & 44.26 & 32.79 & 47.53 & 86.18 & 9.12 & 28.62 & 54.84 \\
        \quad DocRLVR (Task 2: VPL) & 57.77 & 37.15 & 47.54 & 48.29 & 89.67 & 13.88 & 40.20 & 57.81 \\
        \midrule
        \multicolumn{9}{l}{\textit{Joint Optimization}} \\
        \quad Simple Mixing  & 53.93 & 40.27 & 46.03 & 47.89 & 88.25 & 11.23 & 31.49 & 55.63 \\
        \quad Curriculum (VPL $\rightarrow$ GPR) & 58.50 & 45.31 & 38.52 & 49.76 & 88.61 & 11.79 & 35.98 & 56.83 \\
        \quad Curriculum (GPR $\rightarrow$ VPL) & 57.93 & 42.03 & 51.73 & 51.05 & 88.18 & 12.91 & 37.01 & 57.36 \\
        \bottomrule
    \end{tabular}
    \end{fittable}
    \caption{Results of joint optimization strategies.}
    \label{tab:task_synergy}
\end{table}

For curriculum training, we use a consensus-based data filtering strategy. When transferring from an initial task to a target task, we evaluate each target-task training sample $x$ using the checkpoint obtained from the initial task. For each sample, the model generates $K=8$ responses by Monte Carlo sampling. A sampled response $y_k$ is counted as successful if its verifiable reward $\mathcal{V}(y_k, y^*)$ exceeds a threshold $\tau=0.8$. We define the consensus score as
\begin{equation}
    \mathcal{C}(x) = \sum_{k=1}^{K} \mathbb{1}[\mathcal{V}(y_k, y^*) > \tau].
\end{equation}
To avoid training on both trivial and excessively difficult samples, we retain only instances with intermediate consensus:
\begin{equation}
    \hat{\mathcal{D}} = \{x \in \mathcal{D} \mid 1 \le \mathcal{C}(x) \le K-1\}.
\end{equation}

As a simple joint-training baseline, we also mix GPR and VPL training data with a 1:3 ratio and train for one epoch. For curriculum-based optimization, the model is first trained on the initial task for one epoch, \textcolor{black}{and then for another epoch on 1,800 filtered target-task samples together with 200 samples from the initial task.} We evaluate all strategies using Qwen3-VL-4B on MMLongBench-Doc and the DUDE evidence subset.

Table~\ref{tab:task_synergy} shows that simple mixing already yields meaningful transfer of fine-grained grounding ability. Compared with isolated GPR training, simple mixing improves DUDE grounding metrics from $9.12$ to $11.23$ on IoU@0.5, from $28.62$ to $31.49$ on IoU@0.1, and from $54.84$ to $55.63$ on ANLS. This indicates that jointly training with VPL data can already inject part of the localization capability into the model, even under a naive mixing strategy. However, its gains on MMLongBench-Doc remain limited, with an overall score of $47.89$, suggesting that simple mixing does not fully exploit the complementarity between the two tasks.

Curriculum-based optimization yields a stronger fusion. \emph{Curriculum (VPL$\rightarrow$GPR)} improves the MMLongBench-Doc overall score to $49.76$, which is $+2.23$ points over isolated GPR and $+1.47$ points over isolated VPL, while maintaining solid grounding performance on DUDE. This suggests that a VPL-initialized model can still benefit substantially from subsequent global routing training.

Among all joint strategies, \emph{Curriculum (GPR$\rightarrow$VPL)} provides the best overall trade-off. It achieves $51.05$ overall on MMLongBench-Doc, improving by $+3.52$ points over isolated GPR and by $+2.76$ points over isolated VPL. At the same time, it largely preserves DUDE performance, reaching $57.36$ ANLS, which is only $0.45$ below isolated VPL ($57.81$) and remains clearly above isolated GPR ($54.84$). This pattern suggests that learning document-level organization first, and then refining local grounding, is a more effective way to combine the strengths of the two proxy tasks.

Overall, these results suggest that the benefit of joint optimization does not come from naive data mixing alone. Instead, a curriculum schedule provides a better mechanism for fusing the global routing gains of GPR with the fine-grained grounding gains of VPL, leading to substantially stronger long-document QA performance while largely retaining downstream grounding quality.

\end{document}